\PassOptionsToPackage{unicode}{hyperref}
\PassOptionsToPackage{hyphens}{url}
\PassOptionsToPackage{dvipsnames,svgnames,x11names}{xcolor}
\documentclass[
  12pt]{article}

\usepackage{amsmath,amssymb}
\usepackage{iftex}
\ifPDFTeX
  \usepackage[T1]{fontenc}
  \usepackage[utf8]{inputenc}
  \usepackage{textcomp} % provide euro and other symbols
\else % if luatex or xetex
  \usepackage{unicode-math}
  \defaultfontfeatures{Scale=MatchLowercase}
  \defaultfontfeatures[\rmfamily]{Ligatures=TeX,Scale=1}
\fi
\usepackage{lmodern}
\ifPDFTeX\else  
\fi
\IfFileExists{upquote.sty}{\usepackage{upquote}}{}
\IfFileExists{microtype.sty}{% use microtype if available
  \usepackage[]{microtype}
  \UseMicrotypeSet[protrusion]{basicmath} % disable protrusion for tt fonts
}{}
\makeatletter
\@ifundefined{KOMAClassName}{% if non-KOMA class
  \IfFileExists{parskip.sty}{%
    \usepackage{parskip}
  }{% else
    \setlength{\parindent}{0pt}
    \setlength{\parskip}{6pt plus 2pt minus 1pt}}
}{% if KOMA class
  \KOMAoptions{parskip=half}}
\makeatother
\usepackage{xcolor}
\makeatletter
\ifx\paragraph\undefined\else
  \let\oldparagraph\paragraph
  \renewcommand{\paragraph}{
    \@ifstar
      \xxxParagraphStar
      \xxxParagraphNoStar
  }
  \newcommand{\xxxParagraphStar}[1]{\oldparagraph*{#1}\mbox{}}
  \newcommand{\xxxParagraphNoStar}[1]{\oldparagraph{#1}\mbox{}}
\fi
\ifx\subparagraph\undefined\else
  \let\oldsubparagraph\subparagraph
  \renewcommand{\subparagraph}{
    \@ifstar
      \xxxSubParagraphStar
      \xxxSubParagraphNoStar
  }
  \newcommand{\xxxSubParagraphStar}[1]{\oldsubparagraph*{#1}\mbox{}}
  \newcommand{\xxxSubParagraphNoStar}[1]{\oldsubparagraph{#1}\mbox{}}
\fi
\makeatother

\usepackage{longtable,booktabs,array}
\usepackage{calc} % for calculating minipage widths
\usepackage{etoolbox}
\makeatletter
\patchcmd\longtable{\par}{\if@noskipsec\mbox{}\fi\par}{}{}
\makeatother
\IfFileExists{footnotehyper.sty}{\usepackage{footnotehyper}}{\usepackage{footnote}}
\makesavenoteenv{longtable}
\usepackage{graphicx}
\makeatletter
\def\maxwidth{\ifdim\Gin@nat@width>\linewidth\linewidth\else\Gin@nat@width\fi}
\def\maxheight{\ifdim\Gin@nat@height>\textheight\textheight\else\Gin@nat@height\fi}
\makeatother
\setkeys{Gin}{width=\maxwidth,height=\maxheight,keepaspectratio}
\makeatletter
\def\fps@figure{htbp}
\makeatother

\makeatletter
\@ifpackageloaded{caption}{}{\usepackage{caption}}
\AtBeginDocument{%
\ifdefined\contentsname
  \renewcommand*\contentsname{Table of contents}
\else
  \newcommand\contentsname{Table of contents}
\fi
\ifdefined\listfigurename
  \renewcommand*\listfigurename{List of Figures}
\else
  \newcommand\listfigurename{List of Figures}
\fi
\ifdefined\listtablename
  \renewcommand*\listtablename{List of Tables}
\else
  \newcommand\listtablename{List of Tables}
\fi
\ifdefined\figurename
  \renewcommand*\figurename{Figure}
\else
  \newcommand\figurename{Figure}
\fi
\ifdefined\tablename
  \renewcommand*\tablename{Table}
\else
  \newcommand\tablename{Table}
\fi
}
\@ifpackageloaded{float}{}{\usepackage{float}}
\floatstyle{ruled}
\@ifundefined{c@chapter}{\newfloat{codelisting}{h}{lop}}{\newfloat{codelisting}{h}{lop}[chapter]}
\floatname{codelisting}{Listing}

\makeatother
\makeatletter
\@ifpackageloaded{caption}{}{\usepackage{caption}}
\@ifpackageloaded{subcaption}{}{\usepackage{subcaption}}
\makeatother

\newtheorem{assumption}{Assumption}
\newtheorem{theorem}{Theorem}
\newtheorem{lemma}{Lemma}

\newtheorem{remark}{Remark}
\newtheorem{corollary}{Corollary}

\ifLuaTeX
  \usepackage{selnolig}  % disable illegal ligatures
\fi
\usepackage[]{natbib}
\usepackage{bookmark}

\IfFileExists{xurl.sty}{\usepackage{xurl}}{} % add URL line breaks if available
\hypersetup{
  pdftitle={Title},
  pdfauthor={Author 1; Author 2},
  pdfkeywords={3 to 6 keywords, that do not appear in the title},
  colorlinks=true,
  linkcolor={blue},
  filecolor={Maroon},
  citecolor={Blue},
  urlcolor={Blue},
  pdfcreator={LaTeX via pandoc}}

\newcommand{\anon}{1}

\begin{document}

\def\spacingset#1{\renewcommand{\baselinestretch}%
{#1}\small\normalsize} \spacingset{1}

%%%%%%%%%%%%%%%%%%%%%%%%%%%%%%%%%%%%%%%%%%%%%%%%%%%%%%%%%%%%%%%%%%%%%%%%%%%%%%

\if1\anon
{
  \title{\bf Optimal Calibration and Power Limits for Large Language Model Watermark Detection}
  \author{Caixing Wang$^1\thanks{Co-first authors}$, Chao Ying$^{1*}$, Xingdong Feng$^{2\dag}$, Xin He$^2\thanks{Corresponding authors}$  \vspace{0.2em} \\ 
    $^1$ \textit{School of Statistics and Data Science, Southeast University}\\
    $^2$ \textit{School of Statistics and Data Science \& Institute of Big Data Research,\kern-1.5pt}\\
    \textit{Shanghai University of Finance and Economics}}
     \date{}
  \maketitle
} \fi

\if0\anon
{
  \bigskip
  \bigskip
  \bigskip
  \begin{center}
    {\LARGE\bf Optimal Calibration and Power Limits for Large Language Model Watermark Detection}
\end{center}
  \medskip
} \fi

\bigskip
\begin{abstract}
Watermarking provides a principled way to distinguish text generated by large language models (LLMs) from human-written text. Standard watermark detectors control the false positive rate (FPR) only by averaging over a random secret key. In practice, however, the same key is often used to verify many texts, and the FPR for that key can substantially exceed the nominal level. In this paper, we propose a distribution-free calibration method
that controls the FPR for every fixed key while preserving fixed-text validity.  Our randomized threshold rule uses the number of false positives
among unwatermarked calibration texts to decide whether to retain an initial rejection. For a given detector, we bound the worst-case relative power loss across keys and establish its minimax sharpness by constructing a least favorable green-list model. We also derive sharp asymptotics for this loss and identify a phase transition under distribution shift. We then establish a finite-sample upper bound on the worst-case power of any jointly valid test, where power is averaged over keys for each alternative. For green-list watermarks, we give conditions under which the calibrated test asymptotically attains the power bound at a suitably chosen initial significance level. The detection boundary is given in terms of effective text length. Finally, we demonstrate the effectiveness of our method in controlling fixed-key FPRs while retaining high detection power on both synthetic data and real-world text corpora with OPT-1.3B.

\end{abstract}

\noindent%
{\it Keywords:} Large language model; watermark detection; false positive rate; fixed-key validity; fixed-text validity; Minimax testing
\vfill

\newpage
\spacingset{1.8} % DON'T change the spacing!

\section{Introduction}\label{sec:intro}

Modern large language models (LLMs) can now write fluent text that is often difficult to distinguish from human writing \citep{deepseekai2025deepseekr1, geminiteam2025gemini25}. Although this capability has proven useful across many fields, it also brings practical risks when the source of a text is unclear. In particular, machine-generated text can be used to produce persuasive misinformation at low cost \citep{salvi2025conversational, costello2026convince}, undermine academic and scientific integrity \citep{liang2026generative, zhao2026hallucinated}, and degrade future language models when synthetic text enters web-scale training sets \citep{dohmatob2025strong, yi2026escaping}. These concerns motivate the development of principled methods for deciding whether an observed document was written by a human or produced by an LLM.

Watermarking has emerged as a practical approach to detecting LLM-generated text
\citep{kgw,kuditipudi2024robust,dathathri2024scalable}. A watermarking scheme uses a secret key to guide the sampling of tokens during text generation, thereby inducing a statistical
dependence between the generated text and the secret key. The resulting signal is designed to be imperceptible to human readers but detectable by a verifier with access to the key.
From a statistical perspective, watermark detection can be formulated as a hypothesis testing problem \citep{li2025statistical,li2026robust},
\[
H_0:\ \text{the text is unwatermarked}
\quad \text{vs} \quad
H_1:\ \text{the text is generated by the watermarked LLM}.
\]
A common approach to controlling the type~I error, also known as the false positive rate (FPR), is to hold the observed text
fixed and average over the randomness of the secret key \citep{kgw,fernandez2023three}.
Specifically, let $A(\boldsymbol{x},k)\in[0,1]$ denote the probability of rejecting $H_0$ given a text $\boldsymbol{x}$ and a key $k$. At a nominal level $\alpha$, the detector
satisfies
\[
\mathbb{E}_{K\sim Q}[A(\boldsymbol{x},K)]
\leq \alpha
\qquad\text{for every }\boldsymbol{x}\in\mathcal X,
\]
where $Q$ is the distribution of the secret key. We refer to this guarantee as \emph{fixed-text validity}.

\begin{figure}[t]
\centering
\includegraphics[width=\linewidth]{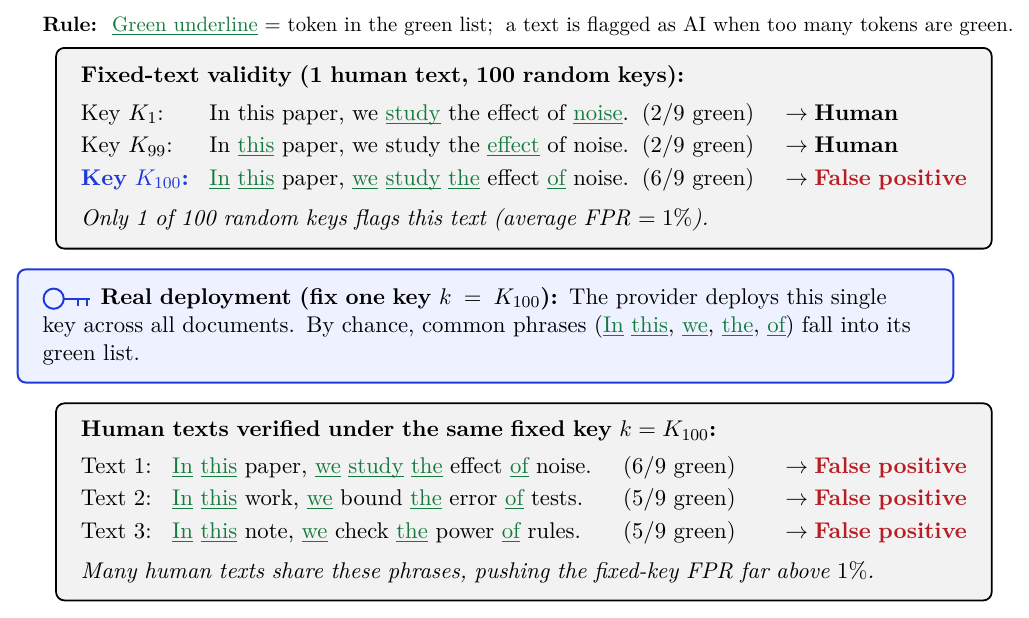}
\caption{Illustration of the effect of key reuse on false positives, where a sentence is classified as watermarked if at least five of its nine words are green (underlined).}
\label{fig:fixed_key_motivation}
\end{figure}

In practice, however, a secret key is often drawn once and used to verify many texts. The FPR for this particular key can substantially exceed the nominal level, even when the average FPR over keys is well controlled. To see why, we consider the green-list watermark detector (GWD) of \citet{kgw}. For each context, the secret key determines a subset of the vocabulary, called the green list. The GWD rejects the null hypothesis when the number of tokens on their respective green lists is unusually large. Figure~\ref{fig:fixed_key_motivation} provides a simple illustration. When the same human-written sentence is tested under $100$ randomly drawn keys, only $K_{100}$ leads to a false
positive, giving an empirical FPR of $1\%$ over keys. Under this particular key, however, the five common words ``In'', ``this'', ``we'', ``the'', and ``of'' are green in all three sentences. Consequently, the detector incorrectly classifies all three sentences as watermarked, leading to the fixed-key FPR substantially
exceed the average FPR over keys.

\begin{figure}[t]
\centering
\includegraphics[width=\linewidth]{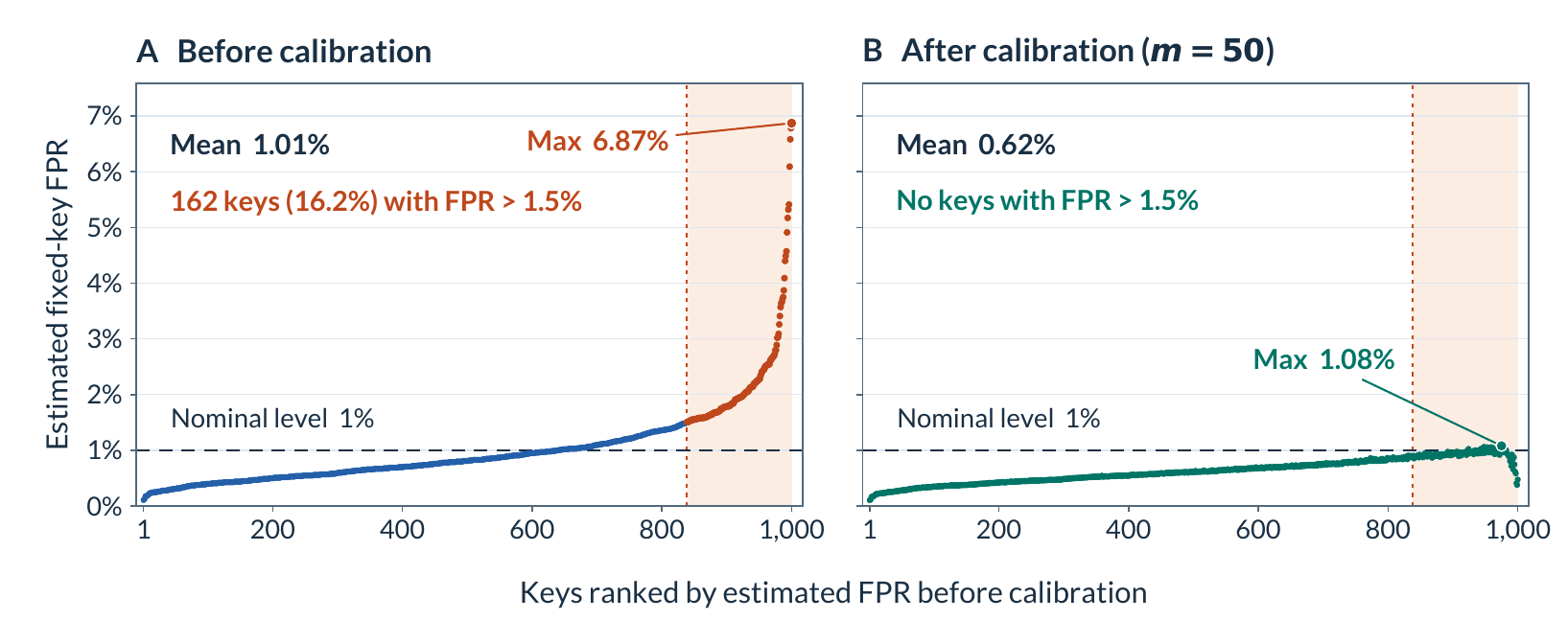}
\caption{Fixed-key FPRs on CodeParrot before and after calibration. The shaded region to the right of the red dashed line indicates keys with pre-calibration FPRs above $1.5\alpha$.}
\label{fig:codeparrot_fpr}
\end{figure}

To further quantify the variation in FPR across keys in practice, we apply the GWD at the nominal level $\alpha=0.01$ to the first $200$ tokens of each of $10{,}000$ Python source files from
CodeParrot. As shown in Panel~A of Figure~\ref{fig:codeparrot_fpr}, at the nominal level $\alpha=0.01$, the estimated FPR
averaged over $1{,}000$ randomly drawn keys is $1.01\%$. Yet, for $16.2\%$ of the keys, the estimated FPR exceeds $1.5\%$, with a maximum of $6.87\%$. These observations motivate an additional requirement on the detector. Letting $P$ denote the distribution of
unwatermarked texts, we require
\[
\mathbb E_{X\sim P}[A(X,k)]\leq\alpha
\qquad\text{for every }k\in\mathcal K,
\]
which we refer to as \emph{fixed-key validity}.

To address this issue, \citet{dao} consider a relaxation of fixed-key validity, termed \emph{probably approximately
correct} (PAC) validity, which requires that
$\mathbb P_{K\sim Q}\left\{
\mathbb E_{X\sim P}[A(X,K)]>\alpha
\right\}\leq\delta$ for some prescribed $\delta\in(0,1)$. By Markov's inequality,
this guarantee can be achieved by applying a fixed-text valid detector at level $\alpha\delta$.
However, PAC validity still allows the FPR to exceed $\alpha$ for a subset of keys. Moreover, choosing a small $\delta$ requires a substantial reduction in the significance level
under this approach, potentially resulting in a considerable loss of detection power.
These limitations raise two fundamental questions:
\begin{center}
\textit{Can we simultaneously achieve fixed-text and fixed-key validity at the nominal level $\alpha$? If so, what is the unavoidable loss of detection power associated with this additional requirement?}    
\end{center}

To answer these questions, we propose a distribution-free calibration method that achieves both fixed-text and fixed-key
validity using a sample of $m$ unwatermarked texts. The key idea is to adjust the rejection probability of the original detector according to its performance on the calibration sample. Specifically, for a given key $k$, let
$J_k$ denote the number of false positives among the $m$ calibration texts. Whenever the original detector rejects the null hypothesis, we retain the rejection with probability $g(J_k)$, where $g$ is a nonincreasing function. We derive the optimal calibration function and characterize
the associated minimax loss of detection power.
As illustrated in Panel~B of Figure~\ref{fig:codeparrot_fpr}, with only $m=50$ calibration texts, our method reduces the
maximum estimated FPR across the same $1{,}000$ keys from $6.87\%$ to $1.08\%$ and the proportion of keys with estimated FPR exceeding $1.5\alpha$ from $16.2\%$ to zero.

Our main theoretical contributions are summarized below. We allow the distribution $R$ of unwatermarked test texts to differ from the calibration distribution $P$, subject to
$\mathrm{TV}(P,R)\leq d$, where $\mathrm{TV}$ denotes the total variation distance. We call a detector \emph{jointly valid} if it satisfies both fixed-text and fixed-key validity.

\begin{itemize}

\item \textbf{Minimax optimal calibration.}
We develop a distribution-free calibration method that guarantees joint validity at level $\alpha$ for any finite calibration sample size $m$. We show that the optimal calibration function takes the form
\[
g^*(j)=c^*\min\{1,(s^*-j)_+\},
\]
where $c^*$ and $s^*$ are obtained through a one-dimensional optimization problem. For keys whose original FPR under $P$ is at most $r$, let $W_m(r;d)$ denote the optimal worst-case
power retention ratio of our method. We establish its minimax optimality among all jointly valid tests through a matching lower bound.

\item \textbf{Sharp power loss and phase transition.}
We characterize the dependence of the minimax relative power loss on the calibration sample size, the significance level,
and the magnitude of distribution shift.
In particular, in the absence of distribution shift, we establish
\[
1-W_m(\alpha;0)
\sim \frac{1}{e}
\sqrt{\frac{1-\alpha}{m\alpha\log(m\alpha)}}
\]
as $m\alpha\to\infty$ with $\alpha$ bounded away from one. Under distribution shift, we identify a phase transition at
\[
d^*(m,\alpha)\sim
\sqrt{\frac{\alpha(1-\alpha)}{m\log(m\alpha)}}.
\]
For $d\geq d^*(m,\alpha)$, the optimal power retention ratio is exactly $\alpha/\min\{\alpha+d,1\}$, revealing an irreducible power loss due to distribution shift.

\item \textbf{Fundamental limits of detection power.}
We further investigate the optimal detection power when both the initial detector and the calibration procedure can be chosen. Let $\beta_T(t)$ and $\beta_m$ denote the optimal worst-case power under fixed-text validity at level $t$ and joint validity at level $\alpha$,
we establish the nonasymptotic upper bound
\[
\beta_m\leq W_m(0;d)\,
\beta_T\left(\frac{\alpha}{W_m(0;d)}\right).
\]
This bound separates the cost of fixed-key validity from the
intrinsic difficulty of watermark detection. In particular,
when $d>\alpha$, the power of any jointly valid detector
cannot exceed $\alpha/d$, regardless of the text length or
watermark strength.

\item \textbf{Minimax optimality and detection boundary
for green-list watermarks.}
For green-list watermarks, we establish the exact minimax optimality of the GWD under fixed-text validity and show that its calibrated version asymptotically attains the preceding
upper bound under suitable conditions. Furthermore, we identify the critical effective text length
\[
n_{\mathrm{eff}}^*
=\frac{\log\{W_m(0;d)/\alpha\}}{I},
\]
where $I$ is the Kullback--Leibler divergence between the least favorable Bernoulli alternative and the Bernoulli null for the green-token indicator. 
\end{itemize}

We complement our theoretical results with simulation studies and real-data experiments to evaluate the effectiveness of our method in controlling fixed-key FPRs while retaining high detection power.

\subsection{Related Work}

\noindent \textbf{Statistical watermarking for large language models.} A central problem in statistical watermarking is the trade-off
between watermark detectability and distortion of the model's output distribution
\citep{huang2023towards,long2025optimized,cai2026towards,he2026optimal}. Several studies have developed watermarking schemes that
preserve the original sampling distribution of the language model \citep{kuditipudi2024robust,xie2025debiasing}.
From a statistical perspective,
\citet{li2025statistical,li2026robust} establish a general framework for evaluating detection efficiency and deriving optimal detection rules, and further characterize the detection boundary under human edits. More recently, \citet{cai2025collision} investigates optimal
watermark detection in the presence of dependence induced by repeated contexts within a text.
Our work focuses on the statistical implications of reusing the same secret key across multiple texts. We characterize the minimax power loss incurred by imposing fixed-key validity
while preserving fixed-text validity.

\noindent \textbf{Validity of watermark detectors.} For the GWD, \citet{fernandez2023three} study a binomial test
that scores only the first occurrence of each context. More generally, resampling the key while holding the text fixed yields a valid randomization $p$-value \citep{kuditipudi2024robust,li2026textgrain}.
\citet{gloaguen2026automark} and \citet{dao} show that fixed-text validity at level $\alpha\delta$ implies $(\alpha,\delta)$-PAC validity. For any given null distribution, the probability of
drawing a key with an FPR above $\alpha$ is at most $\delta$. Conformal calibration controls the FPR under exchangeability \citep{xie2026classroom}. However, \citet{dao} find that thresholds calibrated separately for each key on one corpus can yield inflated FPRs on another. We use the number of false positives in the calibration sample to determine the probability of retaining an initial rejection.
Our rule preserves fixed-text validity for each calibration sample. For every key, the FPR averaged over the test text and the calibration sample is at most $\alpha$ whenever the test
and calibration distributions differ by at most $d$ in total variation.

\noindent \textbf{Conformal inference and distribution shift.} Conformal methods address distribution shift by reweighting
observations \citep{tibshirani2019conformal,barber2023conformal,jin2026model} or adjusting quantile levels \citep{cauchois2024robust}. For a fixed key, the initial detector's binary decisions can
serve as scores in a conformal outlier test
\citep{vovk2005algorithmic,bates2023testing}. If the initial detector rejects the null hypothesis for the test text and for $j$ of the $m$ calibration texts, the nonrandomized conformal $p$-value is $(j+1)/(m+1)$. Under the stronger assumption of i.i.d. observations,
\citet{vovk2025inductive} derives an alternative $p$-value for binary scores given by
$\max_{p\in[0,1]}p\,\mathbb{P}\{\mathrm{Bin}(m,p)\leq j\}$. This corresponds to a nonrandomized threshold rule in our framework in the absence of distribution shift. Our method uses the same count $j$ to retain the initial rejection with probability $g(j)$. We optimize $g$ to maximize worst-case power retention
subject to joint validity under bounded distribution shift.

\section{Problem Setting}\label{sec:setup}
We begin with the green-list watermarking scheme of \citet{kgw} and illustrate the distinction between fixed-text and fixed-key validity. We then formalize these two validity requirements and introduce the optimality criteria for watermark detection.

\subsection{Green-list watermarking}\label{sec:gwd}

Let $\boldsymbol{x}=(x_1,\ldots,x_n)$ be a sequence of $n$ tokens from a vocabulary $\mathcal V$ of size $D$. At position $i$, a context label $h_i$ is determined by the position $i$ and the preceding tokens $\boldsymbol{x}_{<i}=(x_1,\ldots,x_{i-1})$. A common choice is to take $h_i$ as the sequence of the last $w$ tokens. A secret key $K$ assigns to each context label $h$ a subset
$G_h(K)\subset\mathcal V$ of size $b$, referred to as the \emph{green list}. During watermark generation, the language model favors tokens in $G_{h_i}(K)$ at position $i$. Let $\mathcal G_b=\{G\subseteq\mathcal V:|G|=b\}$ denote the collection of all subsets of $\mathcal V$
of size $b$. A secret key $K\sim Q$ assigns to each context label $h$ a green list $G_h(K)\in\mathcal G_b$.
We assume that, for any collection of distinct context
labels $h_1,\ldots,h_\ell$,
\begin{equation}\label{eq:green_list}
    G_{h_1}(K),\ldots,G_{h_\ell}(K)
    \overset{\mathrm{i.i.d.}}{\sim}
    \operatorname{Unif}(\mathcal G_b).
\end{equation}
In particular, for any $v\in\mathcal V$ and any
context label $h$,
\begin{equation}\label{eq:green_list1}
    \mathbb P_{K\sim Q}\{v\in G_h(K)\}
    =\frac{\binom{D-1}{b-1}}{\binom{D}{b}}
    =\frac{b}{D}=:\pi.
\end{equation}

To detect a watermark, we count the number of positions $i$ at which the observed token $x_i$ belongs to the corresponding green list $G_{h_i}(K)$. For a fixed key $K$, since positions with the same context label share the same green list, we include position $i$ in the count only if its context label has not appeared before \citep{fernandez2023three}. Let $\mathcal I(\boldsymbol{x})$ denote the set of these positions
and $N(\boldsymbol{x})=|\mathcal I(\boldsymbol{x})|$ the number of distinct context labels in $\boldsymbol{x}$. The resulting detection statistic is then defined as
\begin{equation}\label{eq:green_statistic}
    S(\boldsymbol{x},K)=\sum_{i\in\mathcal I(x)}
    \mathbf{1}\{x_i\in G_{h_i}(K)\}.
\end{equation}
By \eqref{eq:green_list} and \eqref{eq:green_list1}, for any fixed text $\boldsymbol{x}$, we have
\begin{equation}\label{eq:green_null}
    S(\boldsymbol{x},K)\sim\operatorname{Bin}(N(\boldsymbol{x}),\pi),
    \qquad K\sim Q,
\end{equation}
where $\operatorname{Bin}(n,p)$ denotes the binomial distribution with $n$ trials and success probability $p$. We therefore reject the null hypothesis of no watermark for sufficiently large values of $S(\boldsymbol{x},K)$.

Let $Z_{\boldsymbol{x}} \sim \operatorname{Bin}(N(\boldsymbol{x}),\pi)$ and let
$t_\alpha(\boldsymbol{x})$ be its $(1-\alpha)$-quantile, where $\alpha$ denotes the significance level.
We define $A_\alpha(\boldsymbol{x},k)$ be the probability that the detector identifies text
$x$ as watermarked using key $k$:
\begin{equation}\label{eq:initial_detector}
A_\alpha(\boldsymbol{x},k)=
\begin{cases}
1, & S(\boldsymbol{x},k)>t_\alpha(\boldsymbol{x}),\\
\eta_\alpha(\boldsymbol{x}), & S(\boldsymbol{x},k)=t_\alpha(\boldsymbol{x}),\\
0, & S(\boldsymbol{x},k)<t_\alpha(\boldsymbol{x}),
\end{cases}
\end{equation}
where
$
\eta_\alpha(\boldsymbol{x})=
\frac{\alpha-\mathbb P(Z_x>t_\alpha(\boldsymbol{x}))}
{\mathbb P(Z_x=t_\alpha(\boldsymbol{x}))}.
$ 
By construction, for every fixed text $x$,
\begin{equation}\label{eq:fixed_text}
    \mathbb E_{K\sim Q}[A_\alpha(\boldsymbol{x},K)]=\alpha.
\end{equation}
For a fixed key $k$, the false positive rate under an unmarked text distribution $P$ is
\[
    p_k:=\mathbb E_{X\sim P}[A_\alpha(X,k)].
\]
Averaging \eqref{eq:fixed_text} over $X\sim P$ yields $\mathbb E_{K\sim Q}[p_K]=\alpha$, although $p_k$ may exceed $\alpha$ for some keys \citep{dao}.

\subsection{False positive control for fixed texts and fixed keys}
The original detector controls the false positive rate for every fixed text, as shown in \eqref{eq:fixed_text}. Our goal is to extend this guarantee to every fixed key
while maintaining the original guarantee.

We first consider whether both guarantees can be achieved using only the observed text $\boldsymbol{x}$ and the key $k$ without sacrificing detection power. Let $\phi(\boldsymbol{x},k)\in[0,1]$ denote the probability that the detector identifies text $x$ as watermarked using key $k$. Since the distribution $P$ of unmarked texts is
generally unknown, we seek distribution-free control of the false positive rate for every fixed key. Specifically, we require
\[
    \mathbb E_{X\sim P}
    [\phi(X,k)]\leq\alpha
    \qquad\text{for all } k \text{ and } P.
\]
Taking $P$ to be a point mass at $\boldsymbol{x}$ yields
$\phi(\boldsymbol{x},k)\leq\alpha$ for every text $\boldsymbol{x}$ and key $k$. Thus, even when the text is watermarked, the probability
of detecting the watermark cannot exceed $\alpha$. 

To overcome this limitation, we assume that, in addition to the text $\boldsymbol{x}$ and the key $k$, the detector observes a calibration sample $\boldsymbol{c}=(\boldsymbol{x}_1,\ldots,\boldsymbol{x}_m)$
of $m$ unmarked texts. The calibration sample enables us to estimate a key's false positive rate on unwatermarked texts and calibrate the detection rule. Let $X$, $K$ and
$\mathcal C=(X_1,\ldots,X_m)$ denote the corresponding random variables. We assume that
\[
    \mathcal C\sim P^m,\qquad
    \mathcal C\perp\!\!\!\perp (X,K),
\]
where $P^m$ denotes its $m$-fold product of P.
Under the null hypothesis, $X$ is independent of $K$ and follows a distribution $R$ that may differ from the calibration distribution $P$. We measure the distribution shift between $P$ and $R$
by their total variation distance and assume that
\[
    \operatorname{TV}(P,R)
    :=\sup_{B\subseteq\mathcal X}|P(B)-R(B)|\leq d,
\]
where $\mathcal X$ is the space of all possible texts and $d\in[0,1]$ is a prespecified parameter.

Let $\phi(\boldsymbol{x},k,\boldsymbol{c})\in[0,1]$ denote the probability that the detector declares $\boldsymbol{x}$ watermarked given the key $k$ and the calibration sample $\boldsymbol{c}$. We require $\phi$ to satisfy the following two conditions for controlling the false positive rate
at level $\alpha$:

\noindent\textbf{(i) Fixed-text validity.}
For every text $\boldsymbol{x}$ and calibration sample
$\boldsymbol{c}$,
\begin{equation}\label{eq:fixed_text_control}
    \mathbb E_{K\sim Q}
    [\phi(\boldsymbol{x},K,\boldsymbol{c})]
    \leq\alpha.
\end{equation}

\noindent\textbf{(ii) Fixed-key validity.}
For every key $k$ and every pair of distributions
$(P,R)$ satisfying $\operatorname{TV}(P,R)\leq d$,
\begin{equation}\label{eq:fixed_key_control}
    \mathbb E_{(X,\mathcal C)\sim R\otimes P^m}
    [\phi(X,k,\mathcal C)]
    \leq\alpha.
\end{equation}
We call a test $\phi$ \emph{jointly valid} at level $\alpha$ if it satisfies both \eqref{eq:fixed_text_control} and
\eqref{eq:fixed_key_control}.

\subsection{Detection power and optimality criteria}

Under the alternative hypothesis, the text $X$ carries a watermark associated with the key $K$. Let $H$ denote the joint distribution of $(X,K)$, with marginal
distribution $Q$ for $K$. The marginal distribution of $X$ under $H$ may differ from $P$ and $R$. Since the calibration sample $\mathcal C$ is independent of $(X,K)$, the detection power of $\phi$ against $H$ is defined as
\begin{equation}\label{eq:detection_power}
    \beta(\phi;H,P)
    :=\mathbb E_{H\otimes P^m}
    [\phi(X,K,\mathcal C)].
\end{equation}
For a class $\mathcal H$ of alternative distributions, we define the worst-case power of $\phi$ as $\inf_{H\in\mathcal H}\beta(\phi;H,P)$. The largest worst-case power attainable by a jointly
valid test with $m$ calibration texts is
\begin{equation}\label{eq:minimax_power}
    \beta_m
    :=\sup_{\phi\ \text{jointly valid}}
    \inf_{H\in\mathcal H}\beta(\phi;H,P).
\end{equation}
In this paper, we are interested in how much detection power is lost by additionally requiring false positive control for every fixed key.

For comparison, let $\mathcal A_t$ denote the class
of tests $A(\boldsymbol{x},k)\in[0,1]$ satisfying $\mathbb E_{K\sim Q}[A(\boldsymbol{x},K)]\leq t$ for every $\boldsymbol{x}\in\mathcal X$. The optimal worst-case power under the fixed-text constraint alone at level $t$ is
\begin{equation}\label{eq:fixed_text_power}
    \beta_{\mathrm T}(t)
    :=\sup_{A\in\mathcal A_t}
    \inf_{H\in\mathcal H}\mathbb E_H[A(X,K)].
\end{equation}
The difference $\beta_{\mathrm T}(\alpha)-\beta_m$ measures the loss in optimal detection power due to the additional fixed-key constraint with respect to significance level $\alpha$. For a given detector $A\in\mathcal A_\alpha$, we further
investigate the relative power loss due to calibration for a fixed key.
Let $H_k$ denote the
conditional distribution of $X$ given $K=k$ under
$H$. For $r\in[0,1]$, define
\[
    \mathcal D_r(A)
    :=\left\{(P,k):
    \mathbb E_{X\sim P}[A(X,k)]\leq r\right\}.
\]
Thus, $(P,k)\in\mathcal D_r(A)$ if the false positive rate of $A$ under $P$ is at most $r$ for key $k$. We define the minimax relative power loss as
\begin{equation}\label{eq:minimax_loss}
\begin{aligned}
    \mathcal L_m(A,r;d)
    :=\inf_{\phi\ \text{jointly valid}}
    \sup_{\substack{(P,k)\in\mathcal D_r(A),\,H\in\mathcal H\\
    \mathbb E_{H_k}[A(X,k)]>0}}
    \left\{
    1-\frac{\mathbb E_{H_k\otimes P^m}
    [\phi(X,k,\mathcal C)]}
    {\mathbb E_{H_k}[A(X,k)]}
    \right\}.
\end{aligned}
\end{equation}
The corresponding optimal power retention ratio is
$\mathcal V_m(A,r;d)=1-\mathcal L_m(A,r;d)$.

\section{Optimal Calibration of Watermark Detectors}\label{sec:calibration}

This section introduces a calibration method that guarantees joint validity for any finite calibration sample size. We then derive
the optimal calibration function and establish its minimax optimality in terms of relative power loss.

\subsection{The proposed calibration method}

Consider a detector $A\in\mathcal A_\alpha$, such as the green-list detector in \eqref{eq:initial_detector}. For a fixed key $k$, we apply $A$ to each of the $m$
unmarked texts in the calibration sample $\mathcal C$. Recall that $A(\boldsymbol{x}_i,k)$ is the probability
of identifying $\boldsymbol{x}_i$ as watermarked. To obtain a binary decision for each text, we generate $U_1,\ldots,U_m\overset{\mathrm{i.i.d.}}{\sim}
\operatorname{Unif}(0,1)$ independently of
$\mathcal C$ and $(X,K)$. We count the number of calibration texts incorrectly identified as watermarked by
\begin{equation}\label{eq:calibration_count}
    J_k=\sum_{i=1}^m
    \mathbf{1}\{U_i\leq A(X_i,k)\}.
\end{equation}
Since each calibration text is independently identified as watermarked with probability $p_k=\mathbb E_{X\sim P}[A(X,k)]$, we have $J_k\sim\operatorname{Bin}(m,p_k)$.
Thus, $J_k/m$ is an unbiased estimator of the false positive rate $p_k$.

Intuitively, a larger value of $J_k$ suggests that $A$ is more likely to produce false positives for key $k$. We therefore
reduce its rejection probability as $J_k$ increases. Specifically, given $J_k$, we say the test text $\boldsymbol{x}$ watermarked with probability $A(\boldsymbol{x},k)g(J_k)$,
where $g:\{0,\ldots,m\}\to[0,1]$ is a nonincreasing function, referred to as the \emph{calibration function}. Averaging over the auxiliary random variables $U_1,\ldots,U_m$, we obtain the calibrated detector
\begin{equation}\label{eq:calibrated_detector}
    \phi_g(\boldsymbol{x},k,\boldsymbol{c})
    =A(\boldsymbol{x},k)
    \mathbb E_U[g(J_k)\mid\mathcal C=\boldsymbol{c}].
\end{equation}
This conditional expectation can be computed directly without generating the $U_i$, since conditional on $\mathcal C=\boldsymbol{c}$, $J_k$ is a sum of independent Bernoulli random variables with success probabilities
$A(\boldsymbol{x}_1,k),\ldots,A(\boldsymbol{x}_m,k)$.

Since $0\leq g\leq 1$, we have
$\phi_g(\boldsymbol{x},k,\boldsymbol{c})
\leq A(\boldsymbol{x},k)$, so $\phi_g$ automatically
satisfies the fixed-text constraint in
\eqref{eq:fixed_text_control}. It remains to choose $g$ so that $\phi_g$ also satisfies
the fixed-key constraint in  \eqref{eq:fixed_key_control}. For any fixed key $k$, the independence of $X$ and
$\mathcal C$ under the null hypothesis gives
\begin{equation}\label{eq:calibrated_fpr}
    \mathbb E_{R\otimes P^m}[\phi_g(X,k,\mathcal C)]
    =\mathbb E_{X\sim R}[A(X,k)]
    \mathbb E_{J\sim\operatorname{Bin}(m,p_k)}[g(J)].
\end{equation}
Since $0\leq A\leq 1$, we have $\big|\mathbb E_{X\sim R}[A(X,k)]-p_k\big|    \leq \operatorname{TV}(P,R)\leq d$, which implies that $\mathbb E_{X\sim R}[A(X,k)]\leq\min\{p_k+d,1\}$. Since $p_k$ is unknown and may vary across keys, it follows from \eqref{eq:calibrated_fpr} that
a sufficient condition for $\phi_g$ to satisfy
\eqref{eq:fixed_key_control} is
\begin{equation}\label{eq:calibration_constraint}
    \min\{p+d,1\}
    \mathbb E_{J\sim\operatorname{Bin}(m,p)}[g(J)]
    \leq\alpha
    \qquad\text{for all }p\in[0,1].
\end{equation}

We next examine the effect of calibration on detection power. Under the alternative hypothesis, the independence
of $\mathcal C$ and $(X,K)$ gives
\begin{equation}\label{eq:calibrated_power}
    \beta(\phi_g;H,P)
    =\mathbb E_{(X,K)\sim H}\left[
    A(X,K)
    \mathbb E_{J\sim\operatorname{Bin}(m,p_K)}[g(J)]
    \right].
\end{equation}

For a fixed key $k$, the calibration sample $\mathcal C$
remains independent of $X$ under the alternative
hypothesis. Thus, for every $(P,k)\in\mathcal D_r(A)$
with $\mathbb E_{H_k}[A(X,k)]>0$, we have
\begin{equation}\label{eq:power_retention_bound}
\begin{aligned}
    \frac{\mathbb E_{H_k\otimes P^m}
    [\phi_g(X,k,\mathcal C)]}
    {\mathbb E_{H_k}[A(X,k)]}
    =\mathbb E_{J\sim\operatorname{Bin}(m,p_k)}[g(J)]\geq\mathbb E_{J\sim\operatorname{Bin}(m,r)}[g(J)],
\end{aligned}
\end{equation}
where the inequality follows from $p_k\leq r$ and
the monotonicity of $g$. Comparing \eqref{eq:calibrated_fpr} and
\eqref{eq:power_retention_bound}, we see that, for
each fixed key, calibration multiplies the false
positive rate and the detection power by the same
factor. We therefore seek a calibration function $g$ that maximizes the lower bound in
\eqref{eq:power_retention_bound} subject to the
constraint in \eqref{eq:calibration_constraint}.

\subsection{Choice of the calibration function}
\label{sec:optimal_calibration}

For ease of notation, define $\mathcal B_p g:=\mathbb E_{J\sim\operatorname{Bin}(m,p)}[g(J)]=\sum_{j=0}^m g(j)\binom{m}{j}p^j(1-p)^{m-j}$. For a given $r\in[0,1]$, the calibration
function is obtained by solving
\begin{equation}\label{eq:optimal_calibration}
\begin{aligned}
    W_m(r;d):=\max_g 
    \mathcal B_r g \quad
    \text{subject to}\quad
    &\min\{p+d,1\}\mathcal B_p g\leq\alpha,
    \quad p\in[0,1],\\
    &1\geq g(0)\geq\cdots\geq g(m)\geq0.
\end{aligned}
\end{equation}
The following lemma shows that it suffices to consider a two-parameter family of calibration functions.

\begin{lemma}[Threshold form of the  calibration function]
\label{lem:threshold}
For any $r,d\in[0,1]$, there exist $c\in[0,1]$
and $s\in[0,m+1]$ such that
\begin{equation}\label{eq:optimal_calibration_form}
    g^*(j)=c\min\{1,(s-j)_+\},
    \qquad j=0,\ldots,m,
\end{equation}
is a solution to \eqref{eq:optimal_calibration},
where $(u)_+:=\max\{u,0\}$.
\end{lemma}

The threshold $s$ determines how many false positives we tolerate in the calibration sample. The scaling factor $c$ controls the probability of retaining a rejection by $A$ when $J_k<s$. For a fixed $s$, we maximize the detection power by choosing the largest $c$ that satisfies \eqref{eq:calibration_constraint}. Writing
$g_s(j)=\min\{1,(s-j)_+\}$, we obtain
\[
    c=\min\left\{1,
    \frac{\alpha}{\displaystyle\max_{p\in[0,1]}
    \min\{p+d,1\}\mathcal B_p g_s}\right\}.
\] 
Let $s_0$ be the largest threshold satisfying
\eqref{eq:calibration_constraint} with $c=1$.
Since increasing $s$ up to $s_0$ can only improve power retention, it suffices to consider $s\geq s_0$. For $s>s_0$, we must take $c<1$ to satisfy \eqref{eq:calibration_constraint}. Whether a larger threshold improves power retention depends on the following quantity. Let $p_0$ be a false positive rate
at which the constraint in \eqref{eq:calibration_constraint}
holds with equality for $g_{s_0}$, that is,
\begin{equation}\label{eq:least_favorable_p}
    \min\{p_0+d,1\}\mathcal B_{p_0}g_{s_0}=\alpha.
\end{equation}

The following theorem gives a solution to
\eqref{eq:optimal_calibration} with $s=s_0$ and $c=1$ when $r\leq p_0$, and with $s>s_0$ and $c<1$ when $r>p_0$.

\begin{theorem}
\label{thm:optimal_calibration}
For any $r,d\in[0,1]$, the optimal value of
\eqref{eq:optimal_calibration} is
\begin{equation}\label{eq:optimal_power_retention}
    W_m(r;d)=
    \begin{cases}
        \mathcal B_r g_{s_0},
        & r\leq p_0,\\[4pt]
        \displaystyle\frac{\alpha}{\min\{r+d,1\}},
        & r>p_0.
    \end{cases}
\end{equation}
The calibration function is given by $g^*(j)=c^*\min\{1,(s^*-j)_+\}$, where $j=0,\ldots,m,$ $c^*$ and $s^*$ can be chosen as follows:
\begin{enumerate}
    \item[(i)] If $r\leq p_0$, take
    $s^*=s_0$ and $c^*=1$.

    \item[(ii)] If $p_0<r<1-d$, there exists
    $s^*\in(s_0,m+1)$ satisfying $
        \left.\frac{\partial}{\partial p}
        \big\{(p+d)\mathcal B_p g_{s^*}\big\}
        \right|_{p=r}=0$.
    For any such $s^*$, take
    $c^*=\frac{\alpha}
        {(r+d)\mathcal B_r g_{s^*}}$.   

    \item[(iii)] If $r>p_0$ and $r+d\geq1$,
    take $s^*=m+1$ and $c^*=\alpha$.
\end{enumerate}
\end{theorem}

When $d=0$, the calibration and test texts follow
the same distribution under the null hypothesis.
By \eqref{eq:least_favorable_p}, we have
$
    \alpha=p_0\mathcal B_{p_0}g_{s_0}\leq p_0.
$
It follows from case~(i) of Theorem~\ref{thm:optimal_calibration} that the same
calibration function $g_{s_0}$ solves
\eqref{eq:optimal_calibration} for all
$r\in[0,\alpha]$ and depends only on the calibration sample size $m$ and the significance level $\alpha$.

When $d>0$, the power loss due to distribution shift may persist even with an arbitrarily large calibration
sample. Indeed, if $r+d>\alpha$, evaluating
\eqref{eq:calibration_constraint} at $p=r$ yields
\[
    \sup_{m\geq 1} W_m(r;d)
    \leq \frac{\alpha}{\min\{r+d,1\}}<1.
\]
Theorem~\ref{thm:optimal_calibration} further shows
that this upper bound is attained whenever $r>p_0$.

\subsection{Minimax optimality}
\label{sec:minimax_optimality}

We now study the minimax relative power loss over all jointly valid tests. Since the proposed detector $\phi_{g^*}$ is jointly valid, combining \eqref{eq:power_retention_bound} with
Theorem~\ref{thm:optimal_calibration} yields
\begin{equation}\label{eq:minimax_loss_upper}
    \mathcal L_m(A,r;d)\leq 1-W_m(r;d)
\end{equation}
for every $A\in\mathcal A_\alpha$ for which
$\mathcal L_m(A,r;d)$ is well defined. We next show that this upper bound is sharp by constructing a least favorable family of watermark detection problems.

\begin{theorem}[Minimax lower bound]
\label{thm:minimax_lower}
For any $m\geq1$, $\alpha\in(0,1)$ and $r,d\in[0,1]$, there exists a single-token green-list model with a binary detector $A\in\mathcal A_\alpha$ and a class of alternatives $\mathcal H$ such that
\begin{equation}\label{eq:minimax_loss_lower}
    \mathcal L_m(A,r;d)=\inf_{\phi\ \text{jointly valid}}
    \sup_{\substack{(P,k)\in\mathcal D_r(A),\,H\in\mathcal H\\
    \mathbb E_{H_k}[A(X,k)]>0}}
    \left\{
    1-\frac{\mathbb E_{H_k\otimes P^m}
    [\phi(X,k,\mathcal C)]}
    {\mathbb E_{H_k}[A(X,k)]}
    \right\}
    \geq 1-W_m(r;d).
\end{equation}
\end{theorem}

Together, \eqref{eq:minimax_loss_upper} and
\eqref{eq:minimax_loss_lower} establish the minimax optimality of the proposed calibration rule, with an exact worst-case relative power loss of $1-W_m(r;d)$. This limitation arises even in a simple green-list model where each text contains only one token. In this example, the original detector has power one. After calibration, however, the maximum power achievable
by any jointly valid test over $\mathcal D_r(A)$ is exactly $W_m(r;d)$.

\begin{remark}
The proof of Theorem~\ref{thm:minimax_lower}
relies on a simple single-token green-list model.
Let $K$ be uniformly distributed over a vocabulary
of size $D\geq\lceil1/\alpha\rceil$, and set $G_h(k)=\{k\}$, $A(\boldsymbol{x},k)=\mathbf 1\{x_1=k\}$. Under the alternative hypothesis, let $X_1=K$ almost surely, so that the original detector has power one for every key. Fix a key $k$ and a token $v\ne k$. For $p\in[0,1]$,
consider the reference distribution
\[
    P_p=p\delta_k+(1-p)\delta_v,
\]
where $\delta_k$ denotes the point mass at $k$.
Under $P_p$, the false positive rate of $A$ for
key $k$ is exactly $p$, and
$J_k\sim\operatorname{Bin}(m,p)$.
Conditional on $J_k=j$, the calibration sample
consists of $j$ copies of $k$ and $m-j$ copies of
$v$ in a uniformly random order.
Since this conditional distribution does not depend
on $p$, the conditional rejection probabilities of
any jointly valid test can be expressed as a function
of $j$ satisfying \eqref{eq:calibration_constraint}.
As shown in the proof, allowing this function to be
nonmonotone does not increase the optimal value of
\eqref{eq:optimal_calibration}. Taking $p=r$ then
gives the desired lower bound.
\end{remark}

\section{Calibration Rates and Phase Transition}\label{sec:power_cost}

Throughout this section, we set $r=\alpha$ and study the power loss due to calibration for keys whose original false positive rates under $P$ are at most $\alpha$. We first determine the rate at which the minimax relative power loss decreases as the calibration sample size $m$ increases in the absence of distribution shift. We then identify the critical level of distribution shift $d$ where the optimal calibration strategy
changes.

\subsection{Power loss without distribution shift}
\label{sec:power_loss_no_shift}

When $d=0$ and $r=\alpha$, Theorem~\ref{thm:optimal_calibration} gives
\begin{equation}\label{eq:power_loss_no_shift}
    1-W_m(\alpha;0)
    =1-\mathcal B_\alpha g_{s_0}
    =\mathbb E_{J\sim\operatorname{Bin}(m,\alpha)}
    [1-g_{s_0}(J)].
\end{equation}
This quantity measures the worst-case fraction of detection power lost through calibration. Since $g_{s_0}$ is nonincreasing,
the power loss $1-\mathcal B_p g_{s_0}$ is maximized at $p=\alpha$ over $p\in[0,\alpha]$.
The following theorem gives the exact asymptotic rates of this loss as $m\alpha\to\infty$.

\begin{theorem}[Asymptotic power loss without distribution shift]
\label{thm:power_loss_no_shift}
Suppose that $d=0$, and let $\alpha=\alpha_m$ be a possibly vanishing significance level satisfying $\alpha\leq 1-\varepsilon$ for some fixed $\varepsilon>0$. If $m\alpha\to\infty$ as $m\to\infty$,
then
\begin{equation}\label{eq:power_loss_rate}
    1-W_m(\alpha;0)
    \sim \frac{1}{e}
    \sqrt{\frac{1-\alpha}{m\alpha\log(m\alpha)}}.
\end{equation}
\end{theorem}

Theorem~\ref{thm:power_loss_no_shift} shows that, in the absence of distribution shift, the original detection power can be asymptotically preserved as $m\alpha\to\infty$. For a fixed significance level $\alpha$, the minimax relative power loss decreases at the rate $(m\log m)^{-1/2}$, which is faster than
the usual parametric rate $m^{-1/2}$.  Moreover, when $\alpha$ is small, the power loss is primarily determined by $m\alpha$, suggesting that a more stringent significance level requires a proportionally larger calibration sample.

\begin{remark}
The logarithmic factor in \eqref{eq:power_loss_rate} reflects the location of the optimal threshold $s_0$. Under the conditions of Theorem~\ref{thm:power_loss_no_shift}, we have $\frac{s_0-m\alpha}{\sqrt{m\alpha(1-\alpha)}} \sim\sqrt{\log(m\alpha)}.$
Thus, calibration starts to discard rejections only when the number of false positives $J$ exceeds its mean by approximately $\sqrt{\log(m\alpha)}$ standard deviations. The resulting power loss is governed by the upper tail of the binomial distribution.    
\end{remark}

\subsection{Phase transition under distribution shift}
\label{sec:phase_transition}

When $d>0$ and $r=\alpha$, Theorem~\ref{thm:optimal_calibration} also gives
\begin{equation}\label{eq:shift_power_bound}
    1-W_m(\alpha;d)
    \geq 1-\frac{\alpha}{\min\{\alpha+d,1\}},
\end{equation}
with equality when $\alpha\geq p_0$. Since $p_0$ depends implicitly on $d$, it remains to identify the threshold of $d$ at which equality holds. The following theorem identifies this critical value and establishes its asymptotic rate.

\begin{theorem}[Phase transition under distribution shift]
\label{thm:phase_transition}
For every $m\geq 1$ and $\alpha\in(0,1)$, there exists $d^*(m,\alpha)\in(0,1-\alpha]$ such that equality holds in \eqref{eq:shift_power_bound}
if and only if $d\geq d^*(m,\alpha)$. Moreover, the choice $c=1$ is optimal if and only if $d\leq d^*(m,\alpha)$. Suppose that $m\alpha\to\infty$ as $m\to\infty$ and
$\alpha\leq 1-\varepsilon$ for some fixed
$\varepsilon>0$. Then
\begin{equation}\label{eq:critical_shift_rate}
    d^*(m,\alpha)\sim
    \sqrt{\frac{\alpha(1-\alpha)}{m\log(m\alpha)}}.
\end{equation}
Furthermore, if $d/d^*(m,\alpha)\to z\in[0,\infty)$,
then
\begin{equation}\label{eq:phase_transition}
    \sqrt{\frac{m\alpha\log(m\alpha)}{1-\alpha}}
    \big\{1-W_m(\alpha;d)\big\}
    \longrightarrow
    \begin{cases}
        e^{z-1}, & 0\leq z\leq 1,\\
        z, & z>1.
    \end{cases}
\end{equation}
\end{theorem}

Theorem~\ref{thm:phase_transition} identifies two distinct calibration strategies. When $d\leq d^*(m,\alpha)$, the choice $s=s_0$ and
$c=1$ achieves optimal power retention. When
$d>d^*(m,\alpha)$, the optimal calibration rule requires a larger threshold $s^*>s_0$ and a smaller scaling factor $c^*<1$.

\begin{figure}[t]
    \centering
    \includegraphics[width=0.8\textwidth]
    {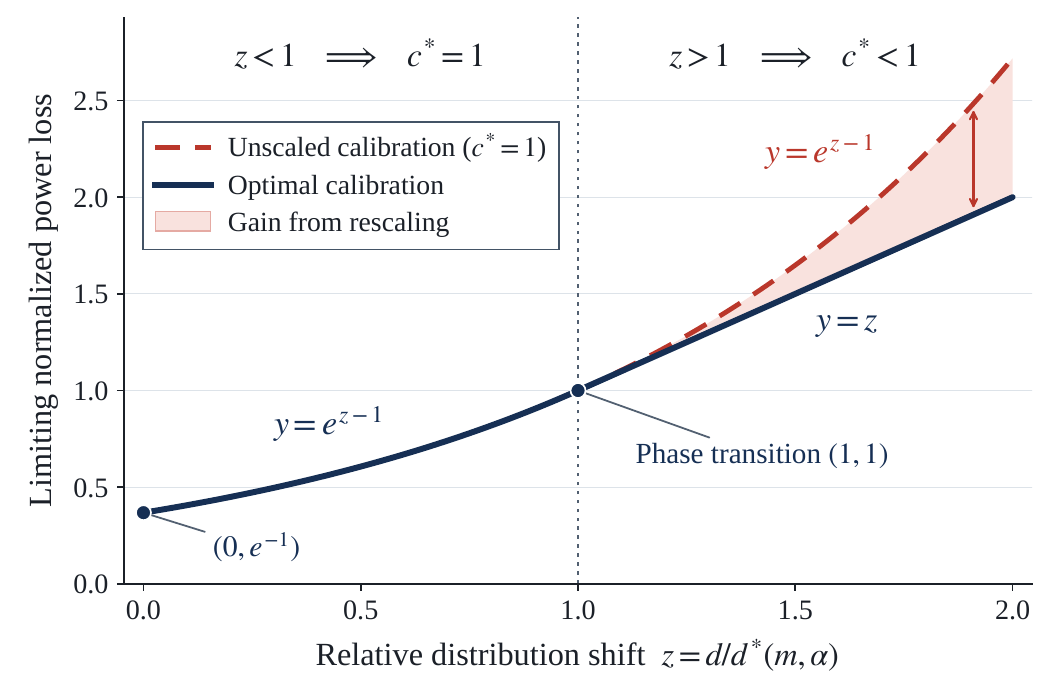}
    \caption{Phase transition in the limiting normalized power loss as a function of the relative distribution shift $z$.}
    \label{fig:phase_transition}
\end{figure}

Here, $z$ measures the magnitude of distribution shift relative to the critical value $d^*(m,\alpha)$. The phase transition in \eqref{eq:phase_transition} occurs at $z=1$. As $z$ increases from $0$ to $1$,
the limiting normalized power loss increases
exponentially from $1/e$ to $1$. When $z=1$, the power loss is asymptotically $e$ times
that in the absence of distribution shift. For $z>1$, the limiting normalized power loss increases linearly with $z$, and the lower bound in \eqref{eq:shift_power_bound} is attained. Figure~\ref{fig:phase_transition} illustrates the phase transition and demonstrates the benefit of rescaling in reducing power loss when $z>1$.

\section{Optimal Power of Jointly Valid Watermark Detectors}\label{sec:opj}

Sections \ref{sec:calibration} and \ref{sec:power_cost} study how much of the power of a given detector $A\in \mathcal{A}_\alpha$ can be retained after calibration. However, a high power retention ratio may still lead to low detection power if $A$ itself has low power. 
In this section, we study the optimal detection power averaged over keys drawn from $Q$. Specifically, we compare the maximum worst-case power $\beta_m$ attainable by any jointly valid test with $\beta_{\mathrm T}(\alpha)$ to quantify the power loss due to the additional fixed-key constraint. We show that, under suitable signal conditions, the calibration rule developed in
Section~\ref{sec:calibration}, applied to a suitably chosen initial detector, is asymptotically minimax optimal.

\subsection{Non-asymptotic bounds on the optimal power}

We first derive an upper bound on $\beta_m$ by
examining how the fixed-key constraint restricts
the rejection probability of any jointly valid test.

\begin{theorem}[Upper bound on optimal power]\label{thm:power_upper}
For any reference distribution $P$ and any nonempty
class $\mathcal H$ of alternative distributions with
key marginal $Q$, the maximum worst-case power over
all jointly valid tests satisfies
\begin{equation}\label{eq:power_upper}
    \beta_m
    =\sup_{\phi\ \text{jointly valid}}
    \inf_{H\in\mathcal H}\beta(\phi;H,P)
    \leq W_m(0;d)\,
    \beta_{\mathrm T}\left(
    \frac{\alpha}{W_m(0;d)}\right).
\end{equation}
\end{theorem}

Theorem~\ref{thm:power_upper} separates the cost of fixed-key error control from the difficulty of watermark detection. In \eqref{eq:power_upper}, the factor $W_m(0;d)$ depends only on $(m,\alpha,d)$, while the fixed-text power function $\beta_{\mathrm T}(\cdot)$ is determined by $(\mathcal H,Q)$ and evaluated at level $\alpha/W_m(0;d)$. Since $\beta_{\mathrm T}\leq 1$, the power of any jointly valid test cannot exceed $W_m(0;d)$, regardless of the watermark strength. Moreover, evaluating \eqref{eq:calibration_constraint}
at $p=0$ gives $d g(0)\leq\alpha$. Consequently, note that $W_m(0;d)=\max_g g(0)$ whenever $d>\alpha$,
\[
    \sup_{m\geq1}\beta_m
    \leq\sup_{m\geq1}W_m(0;d)
    \leq\frac{\alpha}{d}<1.
\]
Thus, the power limitation persists even with an
arbitrarily large calibration sample when distribution shift is large.

\begin{remark}
The two factors in \eqref{eq:power_upper} arise from
the two validity constraints. For any jointly valid
test $\phi$, the fixed-key constraint alone implies $\bar\phi_P(\boldsymbol{x},k):=\mathbb E_{\mathcal C\sim P^m}[\phi(\boldsymbol{x},k,\mathcal C)]\leq W_m(0;d)$ for every $\boldsymbol{x}$, $k$ and $P$. Thus, $W_m(0;d)$ limits the detection power regardless of the watermark strength or text length. On the other hand, the fixed-text constraint implies
that $\frac{\bar\phi_P}{W_m(0;d)}
    \in\mathcal A_{\alpha/W_m(0;d)}.$
The worst-case power of this rescaled test is therefore at most $\beta_{\mathrm T}(\alpha/W_m(0;d))$, which
explains the second factor in \eqref{eq:power_upper}.
\end{remark}

We next derive a lower bound on $\beta_m$ by applying the calibration rule of Section~\ref{sec:calibration}. Unlike Section~\ref{sec:calibration}, where the initial
detector is given, we now choose both the initial detector and its significance level to maximize detection power. Since the optimal
calibration function satisfies
$g^*(j)\leq g^*(0)\leq W_m(0;d)$, for any
$A_t\in\mathcal A_t$, we have
\[
    \mathbb E_{K\sim Q}
    [\phi_{g^*}(\boldsymbol{x},K,\boldsymbol c)]
    \leq W_m(0;d)t.
\]
Thus, the calibrated test satisfies the fixed-text
constraint \eqref{eq:fixed_text_control} whenever $0<t\leq\alpha/W_m(0;d)$. The fixed-key constraint continues to hold for any $t$, since the calibration constraint in \eqref{eq:calibration_constraint} holds for all
$p\in[0,1]$. By the same argument as in
\eqref{eq:power_retention_bound}, the calibration
rule with $g^*$ chosen at $r$ retains at least a
fraction $W_m(r;d)$ of the power of $A_t$ for each
key $k$ satisfying
$\mathbb E_{X\sim P}[A_t(X,k)]\leq r$.
To derive a lower bound on the overall detection
power, we control the probability of the remaining
keys under $Q$. Since $A_t\in\mathcal A_t$,
Markov's inequality gives
\begin{equation}\label{eq:bad_key_probability}
    \mathbb P_{K\sim Q}\left\{
    \mathbb E_{X\sim P}[A_t(X,K)]>r
    \right\}
    \leq
    \frac{\mathbb E_{P\otimes Q}[A_t(X,K)]}{r}
    \leq\frac{t}{r}
\end{equation}
for every $r>0$. Thus, lowering $t$ limits the
proportion of keys for which the false positive
rate exceeds $r$, but may also reduce the detection
power of $A_t$.

The following theorem quantifies this trade-off by
providing a lower bound on the power of the proposed
calibrated test in terms of $t$ and $r$, which in
turn yields a lower bound on $\beta_m$. 

\begin{theorem}[Power of the calibration rule]
\label{thm:power_lower}
For any $0<t,r\leq\alpha/W_m(0;d)$, let
$A_t\in\mathcal A_t$ and let $g^*$ be the optimal
calibration function in
\eqref{eq:optimal_calibration} at $r$.
Then the calibrated test $\phi_{g^*}$ constructed
in Section~\ref{sec:calibration} using all $m$
calibration texts is jointly valid and satisfies
\begin{equation}\label{eq:proposed_power_lower}
    \beta(\phi_{g^*};H,P)
    \geq W_m(r;d)
    \left(\mathbb E_H[A_t(X,K)]-\frac{t}{r}\right)_+
\end{equation}
for every reference distribution $P$ and every
$H\in\mathcal H$. Consequently,
\begin{equation}\label{eq:power_lower}
    \beta_m
    \geq W_m(r;d)
    \left(\beta_{\mathrm T}(t)-\frac{t}{r}\right)_+.
\end{equation}
\end{theorem}

To study the effect of $t$ on detection power,
we first choose $r$ as a function of $t$. A larger $r$ increases the factor $(\beta_{\mathrm T}(t)-t/r)_+$ in \eqref{eq:power_lower}, but may also reduce the power retention ratio $W_m(r;d)$. To balance these two effects, we take $r=\sqrt{\alpha t/W_m(0;d)}$ and follow the inequality $\frac{W_m(r;d)}{W_m(0;d)}
\geq 1-\frac{rW_m(0;d)}{\alpha}$. With this choice of $r$, combining \eqref{eq:power_lower} with \eqref{eq:power_upper} yields 
\begin{equation}\label{eq:power_lower_explicit}
\begin{aligned}
    &\left(1-\sqrt{\frac{tW_m(0;d)}{\alpha}}\right)
    \left(\beta_{\mathrm T}(t)
    -\sqrt{\frac{tW_m(0;d)}{\alpha}}\right)_+
    \leq\frac{\beta_m}{W_m(0;d)}
    \leq\beta_{\mathrm T}\left(
    \frac{\alpha}{W_m(0;d)}\right).
\end{aligned}
\end{equation}

\subsection{Asymptotic minimax optimality}
In this section, we establish conditions under
which the proposed calibrated test asymptotically
attains the optimal worst-case power $\beta_m$
among all jointly valid tests.  Throughout this subsection, we consider the asymptotic setting $n\to\infty$, allowing $m$, $\alpha$, $d$ and
$t$ to depend on $n$. We suppress this dependence
in the notation.

\begin{theorem}[Asymptotic minimax optimality]
\label{thm:asymptotic_minimax}
Suppose that $0<t\leq\alpha/W_m(0;d)$ satisfies
\begin{equation}\label{eq:asymptotic_conditions}
    \frac{tW_m(0;d)}{\alpha}\to0,
    \qquad
    \beta_{\mathrm T}\left(
    \frac{\alpha}{W_m(0;d)}\right)
    -\beta_{\mathrm T}(t)\to0.
\end{equation}
Let $A_t\in\mathcal A_t$ satisfy $\inf_{H\in\mathcal H}\mathbb E_H[A_t(X,K)]
    =\beta_{\mathrm T}(t)+o(1)$ and let $g^*$ be the optimal calibration function
in \eqref{eq:optimal_calibration} at
$r=\sqrt{\alpha t/W_m(0;d)}$.
Then, for every reference distribution $P$,
\begin{equation}\label{eq:asymptotic_power}
\begin{aligned}
    \frac{\inf_{H\in\mathcal H}
    \beta(\phi_{g^*};H,P)}{W_m(0;d)}
    =\frac{\beta_m}{W_m(0;d)}+o(1)=\beta_{\mathrm T}\left(
    \frac{\alpha}{W_m(0;d)}\right)+o(1).
\end{aligned}
\end{equation}
If, in addition,
$\liminf\beta_{\mathrm T}(\alpha/W_m(0;d))>0$,
then
\begin{equation}\label{eq:asymptotic_minimax}
\begin{aligned}
    \inf_{H\in\mathcal H}\beta(\phi_{g^*};H,P)
    \sim\beta_m
    \sim W_m(0;d)\,
    \beta_{\mathrm T}\left(
    \frac{\alpha}{W_m(0;d)}\right).
\end{aligned}
\end{equation}
\end{theorem}

Theorem~\ref{thm:asymptotic_minimax} shows that the
calibration rule of Section~\ref{sec:calibration},
when applied to a nearly optimal fixed-text detector $A_t$, asymptotically attains the upper bound in Theorem~\ref{thm:power_upper}. The conditions in \eqref{eq:asymptotic_conditions}
require that lowering the significance level from
$\alpha/W_m(0;d)$ to $t=o(\alpha/W_m(0;d))$ incurs
a negligible loss in optimal fixed-text power. 
In the strong-signal regime, the optimal detector
can identify nearly all watermarked texts even at
the lower significance level $t$, that is,
\[
    \beta_{\mathrm T}(t)\to1
    \quad\text{and}\quad
    \beta_{\mathrm T}\left(
    \frac{\alpha}{W_m(0;d)}\right)\to1.
\]
In the weak-signal regime, the optimal power may
remain below one. The conditions in
\eqref{eq:asymptotic_conditions} still hold if
\[
    \beta_{\mathrm T}(t)\to\rho
    \quad\text{and}\quad
    \beta_{\mathrm T}\left(
    \frac{\alpha}{W_m(0;d)}\right)\to\rho
\]
for some $\rho\in(0,1)$.

\subsection{Minimax power of green-list watermark detectors}
\label{sec:green_list_power}
In this section, we return to the green-list watermarking case \cite{kgw} to verify \eqref{eq:asymptotic_conditions} under explicit conditions on the watermark strength and text length. Recall that $\mathcal I(X)$ contains
the positions where each context label first appears. We further assume that the watermark only appears at these positions. Let $\mu_i(v)$ denote the probability of generating token $v$ at position $i$ given the preceding tokens $X_{<i}$ before applying the watermark. Under the alternative hypothesis, for each $i\in\mathcal I(X)$,
\begin{equation}\label{eq:green_list_alternative}
    \mathbb P(X_i=v\mid X_{<i},K)
    =
    \frac{\mu_i(v)\exp\{\xi\mathbf 1\{v\in G_{h_i}(K)\}\}}
    {1+(e^\xi-1)\sum_{u\in G_{h_i}(K)}\mu_i(u)},
    \qquad v\in\mathcal V,
\end{equation}
where $\xi>0$ controls the watermark strength.
For $i\notin\mathcal I(X)$, tokens are sampled
directly from $\mu_i$. 

\begin{assumption}[Token distributions]
\label{ass:token_distributions}
For each $i=1,\ldots,n$, the token distribution
$\mu_i$ belongs to a nonempty compact class
$\mathcal M$ of probability distributions on
$\mathcal V$. Moreover, for any $\mu\in\mathcal M$
and any permutation $\sigma$ of $\mathcal V$, we have $(\mu(\sigma(v)))_{v\in\mathcal V}\in\mathcal M$.
\end{assumption}

The permutation condition means that if
$\mu\in\mathcal M$, then exchanging the probabilities of any two tokens also yields a distribution in $\mathcal M$. For example, $\mathcal M$ may consist of all probability distributions satisfying
\[
    \max_{v\in\mathcal V}\mu(v)\leq B,
    \qquad 1/D\leq B<1.
\]

Let $\mathcal H$ denote the class of joint distributions
of $(X,K)$ induced by the above watermarking scheme
as the conditional token distributions $\mu_i$ vary
over $\mathcal M$. For any $\mu\in\mathcal M$ and
$G\in\mathcal G_b$, write
$\mu(G):=\sum_{v\in G}\mu(v)$. Since the green list at each eligible position is uniformly distributed over $\mathcal G_b$, we average the probability of generating a green token over all possible green lists. Taking the minimum over all $\mu\in\mathcal M$ gives \begin{equation}\label{eq:least_favorable_green_prob}
    q_*:=\min_{\mu\in\mathcal M}
    \mathbb E_{G\sim\operatorname{Unif}(\mathcal G_b)}
    \left[
    \frac{e^\xi\mu(G)}
    {1+(e^\xi-1)\mu(G)}
    \right].
\end{equation}
Since $\xi>0$ and $\mathbb E_G[\mu(G)]=\pi$ for
every $\mu\in\mathcal M$, we have $q_*\geq\pi$,
where $q_*-\pi$ measures the smallest increase in
the probability of generating a green token due to
watermarking. In particular, $q_*>\pi$ whenever
$\max_{v\in\mathcal V}\mu(v)\leq B<1$
for every $\mu\in\mathcal M$.

We first consider the case where all texts have
the same effective length, that is,
$N(\boldsymbol{x})=n_{\mathrm{eff}}$ for every
$\boldsymbol{x}\in\mathcal X$. Recall that, for
any fixed text $\boldsymbol{x}$,
$S(\boldsymbol{x},K)\sim
\operatorname{Bin}(n_{\mathrm{eff}},\pi)$ under
$K\sim Q$. Consider the following auxiliary binomial
testing problem
\[
    H_0: Z\sim\operatorname{Bin}(n_{\mathrm{eff}},\pi)
    \qquad\text{versus}\qquad
    H_1: Z\sim\operatorname{Bin}(n_{\mathrm{eff}},q_*).
\]
The power of the green-list detector $A_\alpha$
defined in \eqref{eq:initial_detector} against
the binomial alternative $H_1$ is
\begin{equation}\label{eq:binomial_power}
    B_{n_{\mathrm{eff}}}(\alpha,q_*)
    :=\mathbb P_{H_1}\{Z>t_\alpha(\boldsymbol{x})\}
    +\eta_\alpha(\boldsymbol{x})
    \mathbb P_{H_1}\{Z=t_\alpha(\boldsymbol{x})\}.
\end{equation}
For a general significance level $t\in(0,1)$,
we define $A_t$ and $B_{n_{\mathrm{eff}}}(t,q_*)$
by replacing $\alpha$ with $t$ in
\eqref{eq:initial_detector} and
\eqref{eq:binomial_power}, respectively.

The following theorem shows that
$B_{n_{\mathrm{eff}}}(t,q_*)$ coincides with the
optimal fixed-text power $\beta_{\mathrm T}(t)$
and provides an explicit choice of $t$ satisfying
\eqref{eq:asymptotic_conditions}.

\begin{theorem}[Minimax power of green-list detectors]
\label{thm:green_list_power}
Suppose that Assumption~\ref{ass:token_distributions} holds, the green-list detector $A_t$ is minimax optimal
under the fixed-text constraint for every $t\in(0,1)$,
with
\begin{equation}\label{eq:green_list_minimax_power}
    \inf_{H\in\mathcal H}\mathbb E_H[A_t(X,K)]
    =\beta_{\mathrm T}(t)
    =B_{n_{\mathrm{eff}}}(t,q_*).
\end{equation}
Moreover, suppose that $q_*>\pi$, then for all $n_{\mathrm{eff}}\geq2$, $m\geq1$, $\alpha\in(0,1)$ and $d\in[0,1]$, we have
\begin{equation}\label{eq:green_list_power_gap}
\begin{aligned}
    0\leq
    \beta_{\mathrm T}\left(
    \frac{\alpha}{W_m(0;d)}\right)
    -\frac{\beta_m}{W_m(0;d)}
    \leq
    \left(2+\frac{1-\pi}{2(q_*-\pi)}
    \sqrt{\frac{q_*}{1-q_*}}\right)
    \frac{\log n_{\mathrm{eff}}}
    {\sqrt{n_{\mathrm{eff}}}}.
\end{aligned}
\end{equation}
In particular, suppose that $\pi\in(0,1)$ is fixed
and $0<\xi\leq\bar{\xi}$ for some constant
$\bar{\xi}<\infty$. If
\begin{equation}\label{eq:green_list_signal_condition}
    \frac{\sqrt{n_{\mathrm{eff}}}(q_*-\pi)}
    {\log n_{\mathrm{eff}}}
    \longrightarrow\infty
\end{equation}
as $n_{\mathrm{eff}}\to\infty$, then the choice
\begin{equation}\label{eq:green_list_level}
    t=\frac{\alpha}
    {n_{\mathrm{eff}}W_m(0;d)}
\end{equation}
satisfies \eqref{eq:asymptotic_conditions}.
\end{theorem}

Theorem~\ref{thm:green_list_power} shows that the
standard green-list detector $A_t$ achieves the
fixed-text minimax power $\beta_{\mathrm T}(t)$
at every significance level $t\in(0,1)$.
The finite-sample bound in \eqref{eq:green_list_power_gap} depends only on
$n_{\mathrm{eff}}$, $\pi$ and $q_*$ and holds
uniformly over $m$, $\alpha$ and $d$.
Moreover, when $\pi$ is fixed and $\xi$ is bounded,
the watermark signal $q_*-\pi$ may decrease with
the effective text length, provided that
$\sqrt{n_{\mathrm{eff}}}(q_*-\pi)$ grows faster
than $\log n_{\mathrm{eff}}$.
Under this condition, the choice
$t=\alpha/\{n_{\mathrm{eff}}W_m(0;d)\}$
satisfies \eqref{eq:asymptotic_conditions}.
Together with Theorem~\ref{thm:asymptotic_minimax},
this implies that the calibrated green-list detector
attains the minimax power up to an additive
$o(W_m(0;d))$ term.

For the auxiliary binomial testing problem,
the log-likelihood ratio of $H_1$ against $H_0$ is
\[
    L(Z)=Z\log\frac{q_*}{\pi}
    +(n_{\mathrm{eff}}-Z)
    \log\frac{1-q_*}{1-\pi}.
\]
Under $H_1$, we have $\mathbb E_{H_1}[L(Z)]=n_{\mathrm{eff}}I$ and $\operatorname{Var}_{H_1}(L(Z))=n_{\mathrm{eff}}V$, where $I$ and $V$
denote the Kullback--Leibler divergence and the relative entropy variance of $\operatorname{Bern}(q_*)$ relative to $\operatorname{Bern}(\pi)$, 
\begin{align*}
    I=q_*\log\frac{q_*}{\pi}
    +(1-q_*)\log\frac{1-q_*}{1-\pi},\qquad
    V=q_*(1-q_*)
    \log^2\left(\frac{q_*(1-\pi)}
    {\pi(1-q_*)}\right).
\end{align*}
Since $\mathbb E_{H_0}[\exp\{L(Z)\}]=1$,
Markov's inequality gives
\[
    \mathbb P_{H_0}\left\{
    L(Z)\geq\log\frac{W_m(0;d)}{\alpha}
    \right\}
    \leq\frac{\alpha}{W_m(0;d)}.
\]
Thus, $\log\{W_m(0;d)/\alpha\}$ is a valid
log-likelihood ratio threshold at the significance
level appearing in Theorem~\ref{thm:power_upper}.
The following corollary characterizes the limiting
detection power in terms of the standardized
difference between the mean log-likelihood ratio
and this threshold.

\begin{corollary}[Detection boundary for green-list watermarks]
\label{cor:green_list_detection_boundary}
Under the assumptions of
Theorem~\ref{thm:green_list_power}, suppose that
$\pi\in(0,1)$ is fixed, $0<\xi\leq\bar{\xi}<\infty$
and \eqref{eq:green_list_signal_condition} holds.
If, as $n_{\mathrm{eff}}\to\infty$,
\begin{equation}\label{eq:green_list_detection_boundary}
    \frac{n_{\mathrm{eff}}I-
    \log\{W_m(0;d)/\alpha\}}
    {\sqrt{n_{\mathrm{eff}}V}}
    \longrightarrow z
\end{equation}
for some $z\in[-\infty,\infty]$, then
\begin{equation}\label{eq:green_list_limiting_power}
    \frac{\beta_m}{W_m(0;d)}
    \longrightarrow\Phi(z),
\end{equation}
where $\Phi$ denotes the standard normal distribution
function. Moreover, the calibrated green-list detector
with $t$ given by \eqref{eq:green_list_level} and
$r=\sqrt{\alpha t/W_m(0;d)}$ satisfies
\[
    \frac{\inf_{H\in\mathcal H}
    \beta(\phi_{g^*};H,P)}
    {W_m(0;d)}
    \longrightarrow\Phi(z).
\]
\end{corollary}

Corollary~\ref{cor:green_list_detection_boundary}
identifies the critical effective text length
\[
    n_{\mathrm{eff}}^*
    :=\frac{\log\{W_m(0;d)/\alpha\}}{I}.
\]
At this critical length, the mean log-likelihood
ratio reaches the detection threshold, and the
optimal detection power is asymptotically half
its upper bound, that is,
$
    \beta_m\sim\frac{W_m(0;d)}{2}.
$
As the effective text length increases beyond this
boundary, the normalized detection power approaches
one when $z=+\infty$. Conversely, it approaches zero
when $z=-\infty$. Since $n_{\mathrm{eff}}^*$ is
inversely proportional to $I$, a stronger watermark
requires fewer eligible tokens to reach the same
fraction of the maximum attainable power.

\section{Simulation Studies}\label{sec:simulation}

In this section, we investigate the finite-sample performance of the proposed calibration method for green-list watermark detection.

\subsection{Simulation settings}
We consider a vocabulary $\mathcal V=\{0,1,\ldots,D-1\}$ of size $D=1000$, where each integer represents a token.
Each synthetic text is represented by a sequence of $n$ tokens $\boldsymbol{x}=(x_1,\ldots,x_n)\in\mathcal V^n$.
We set the green-list size to $b=250$, so that $\pi=b/D=0.25$. Motivated by the position-based construction in \citet{kuditipudi2024robust} and \citet{bagchi2025watermarking}, we take the context label $h_i=i$ for position $i=1,\ldots,n$. Since all context
labels are distinct, we have  $N(\boldsymbol{x})=n_{\mathrm{eff}}=n$
for every text $\boldsymbol{x}$. Following the spike distribution considered in
\citet{li2025statistical} and \citet{li2026robust},
we generate an unwatermarked text using the reference distribution $P(\boldsymbol{x})=\prod_{i=1}^n\mu_i(x_i)$, where 
\[
\mu_i(v)=
\begin{cases}
1-\Delta, & v=0,\\
\Delta/(D-1), & v=1,\ldots,D-1.
\end{cases}
\]
We set $\Delta=0.25$ throughout the experiments. Recall that $\mathcal G_b=\{G\subseteq\mathcal V:|G|=b\}$ denote
the collection of all subsets of $\mathcal V$ of size $b$. We take the key space to be $\mathcal K=\mathcal G_b^n$
and set $Q=\mathrm{Unif}(\mathcal K)$. In each replication, we draw a secret key
$K=(G_1,\ldots,G_n)\sim Q$ and independently generate
a calibration sample $\mathcal C=(X_1,\ldots,X_m)\sim P^m$.
The same key is used for all calibration and test texts.

Under the null hypothesis, we generate the test text $X$
independently of $K$ and $\mathcal C$ from the mixture distribution
\[
R=(1-d)P+d\delta_{\boldsymbol v},
\]
where $\delta_{\boldsymbol v}$ denotes the point mass at
$\boldsymbol v=(1,\ldots,1)\in\mathcal V^n$. This choice of $R$ satisfies the distribution shift condition since
$\mathrm{TV}(P,R)=d\{1-(\Delta/(D-1))^n\}\le d$.  Under the alternative hypothesis, given $K=k$, we independently
sample a token at each position $i$ according to \eqref{eq:green_list_alternative}, using
the token distribution $\mu_i$ specified above, the green list
$G_{h_i}(k)$ and watermark strength $\xi$.
Unless otherwise specified, we set $n=100$, $m=50$, $\xi=2$,
$d=0$ and $\alpha=0.01$ throughout the experiments.
For the proposed method, we take $t=\alpha/10$ and
$r=\sqrt{\alpha t/W_m(0;d)}$.

\noindent\textbf{Competitive methods.} We consider the following detectors for comparison: (1) \textit{Raw $\alpha$}, we apply the randomized binomial test $A_\alpha$ in \eqref{eq:initial_detector} to the green token count of \citet{kgw}; (2) \textit{Raw $t$}, we apply the same test at the reduced level $t=\alpha/10$; (3) \textit{PAC}, following \citet[Theorem~2]{dao}, we apply the same
test at level $\alpha^2/4$ to achieve
$(\alpha/2,\alpha/2)$-PAC validity; (4) \textit{Intersection}, we combine the randomized binomial test in (5) with
a smoothed version \citep{vovk2005algorithmic} of the
conformal test in \cite{dao} and reject only when both tests reject at level $\alpha$; (5) \textit{Cal $\alpha$}, we apply the proposed calibration procedure to $A_\alpha$ with $r=\alpha$; (6)\textit{Cal $t$}, We apply the proposed calibration procedure to $A_t$ with $t=\alpha/10$ and $r=\sqrt{\alpha t/W_m(0;d)}$; (7)\textit{Cal $t_n$} We apply the proposed calibration procedure to $A_{t_n}$ with $t_n=\alpha/\{n_{\mathrm{eff}}W_m(0;d)\}$ as in \eqref{eq:green_list_level}
and $r=\sqrt{\alpha t_n/W_m(0;d)}$.

\noindent\textbf{Evaluation metrics.}
We evaluate each detector $\phi$ in terms of its fixed-key false  positive rate (FPR) and power. Based on $B=10^5$ independent Monte 
Carlo replications, we compute
\[
\begin{aligned}
\widehat{\mathrm{FPR}}_k(\phi)
=\frac{1}{B}\sum_{j=1}^B
\phi(X_0^{(j)},k,\mathcal C_0^{(j)}),\quad \text{and} \quad 
\widehat{\beta}(\phi;H,P)
=\frac{1}{B}\sum_{j=1}^B
\phi(X_1^{(j)},K^{(j)},\mathcal C_1^{(j)}),
\end{aligned}
\]
where $(X_0^{(j)},\mathcal C_0^{(j)})\sim R\otimes P^m$ and
$(X_1^{(j)},K^{(j)},\mathcal C_1^{(j)})\sim H\otimes P^m$.
The key is held fixed when estimating the FPR and independently
drawn from $Q$ in each replication when estimating power.
All detectors share the same Monte Carlo samples.

\subsection{Fixed-key false positive rate control}
We first examine the variation in fixed-key FPRs across keys and the probability that the estimated FPR exceeds $1.5\alpha$ at different text lengths $n$. For a given key $k$, let $\ell=\sum_{i=1}^n\mathbf{1}\{0\in G_{h_i}(k)\}$ denote the number of positions whose green lists contain token $0$. Under the spike distribution, the distribution of the green token
count $S(X,k)$ depends on $k$ only through $\ell$.
Specifically, for any key $k_\ell$ with the corresponding value
of $\ell$, we have
\[
S(X,k_\ell)\overset{d}{=}
\mathrm{Bin}\left(\ell,1-\Delta+
\frac{(b-1)\Delta}{D-1}\right)
+
\mathrm{Bin}\left(n-\ell,
\frac{b\Delta}{D-1}\right),
\]
where the two binomial random variables are independent.

\begin{figure}[t]
    \centering
    \includegraphics[width=\textwidth]{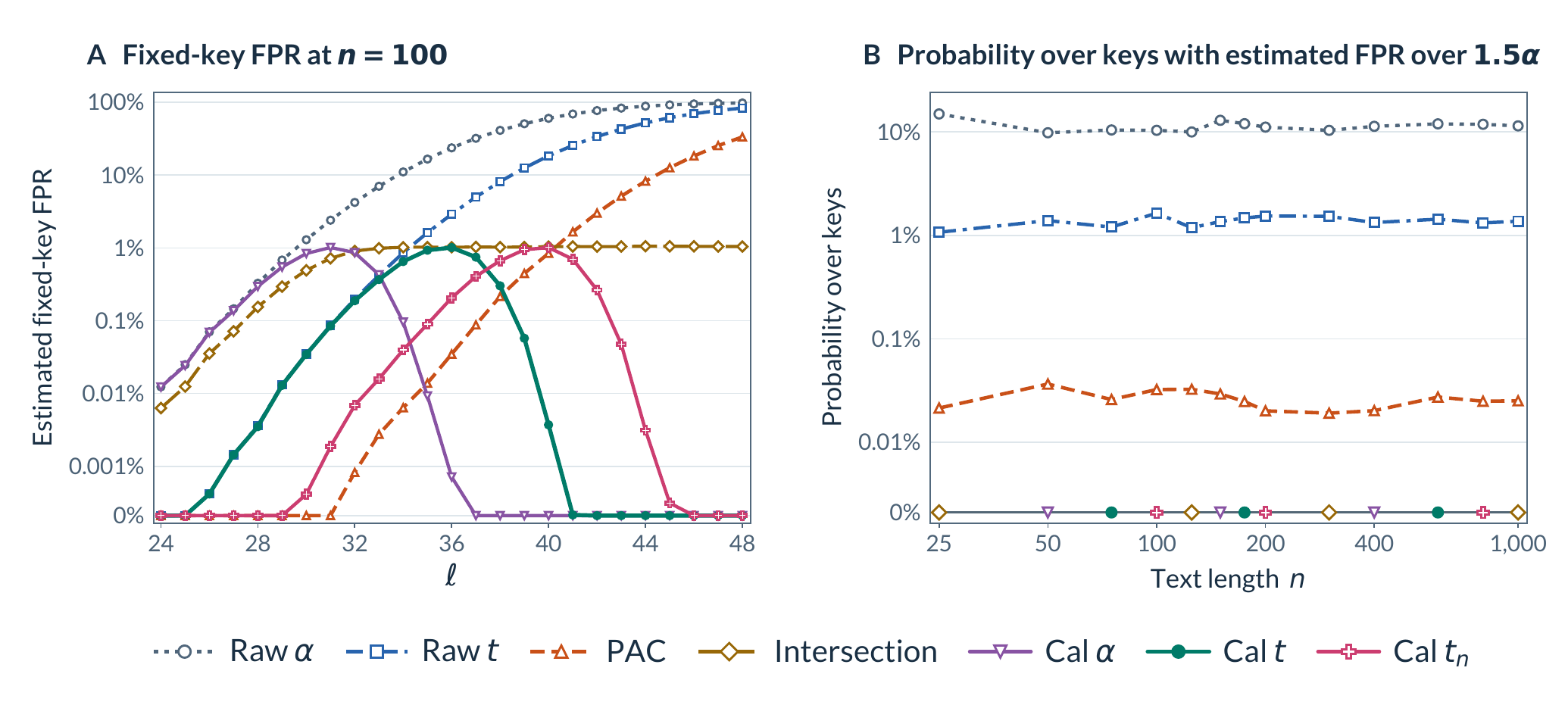}
    \caption{Estimated fixed-key FPRs as functions of $\ell$ for $n=100$ (left) and the probability over keys that the estimated FPR exceeds $1.5\alpha$ as a function of text length $n$ (right).}
    \label{fig:fixed_key_fpr}
\end{figure}

For each $\ell=0,\ldots,n$, we fix a representative key $k_\ell$ and perform $B$ independent Monte Carlo replications.
In each replication, we independently generate one test text and $m$ calibration texts from $P$ by sampling each token from $\mu_i$. We then compute the green token count for each
text according to \eqref{eq:green_statistic}. The same texts are used across all keys and detectors within each replication. Figure~\ref{fig:fixed_key_fpr} (A) plots the estimated fixed-key FPRs of the seven
detectors against $\ell$ for $n=100$, with $\ell\in[24,25,\ldots,48]$. Figure~\ref{fig:fixed_key_fpr} (B) plots the proportion of keys with estimated
FPRs exceeding $1.5\alpha$ against text length $n$ from 25 to 1000.

As shown in Figure~\ref{fig:fixed_key_fpr} (A), the estimated FPRs of Cal $\alpha$ and Cal $t$ are initially close to those of Raw $\alpha$ and
Raw $t$, respectively. As $\ell$ increases, the FPRs of the raw detectors continue to rise toward $100\%$, whereas those of the three proposed detectors peak near $\alpha$ and then
gradually decrease to zero. This is because the calibration rule retains a smaller fraction of initial rejections as the number of false positives in the calibration sample increases. PAC exhibits a similar increasing pattern to the raw detectors, although its lower initial level delays the increase in FPR. For large $\ell$, Intersection effectively reduces to the
conformal test, yielding an estimated FPR close to $\alpha$. Figure~\ref{fig:fixed_key_fpr} (B) shows that none of the three proposed detectors exhibits an estimated fixed-key FPR exceeding $1.5\alpha$ across all key types and text lengths considered. Intersection achieves similar results, whereas Raw $\alpha$, Raw $t$, and PAC exhibit positive exceedance probabilities
throughout.

\begin{figure}[t]
    \centering
    \includegraphics[width=\textwidth]{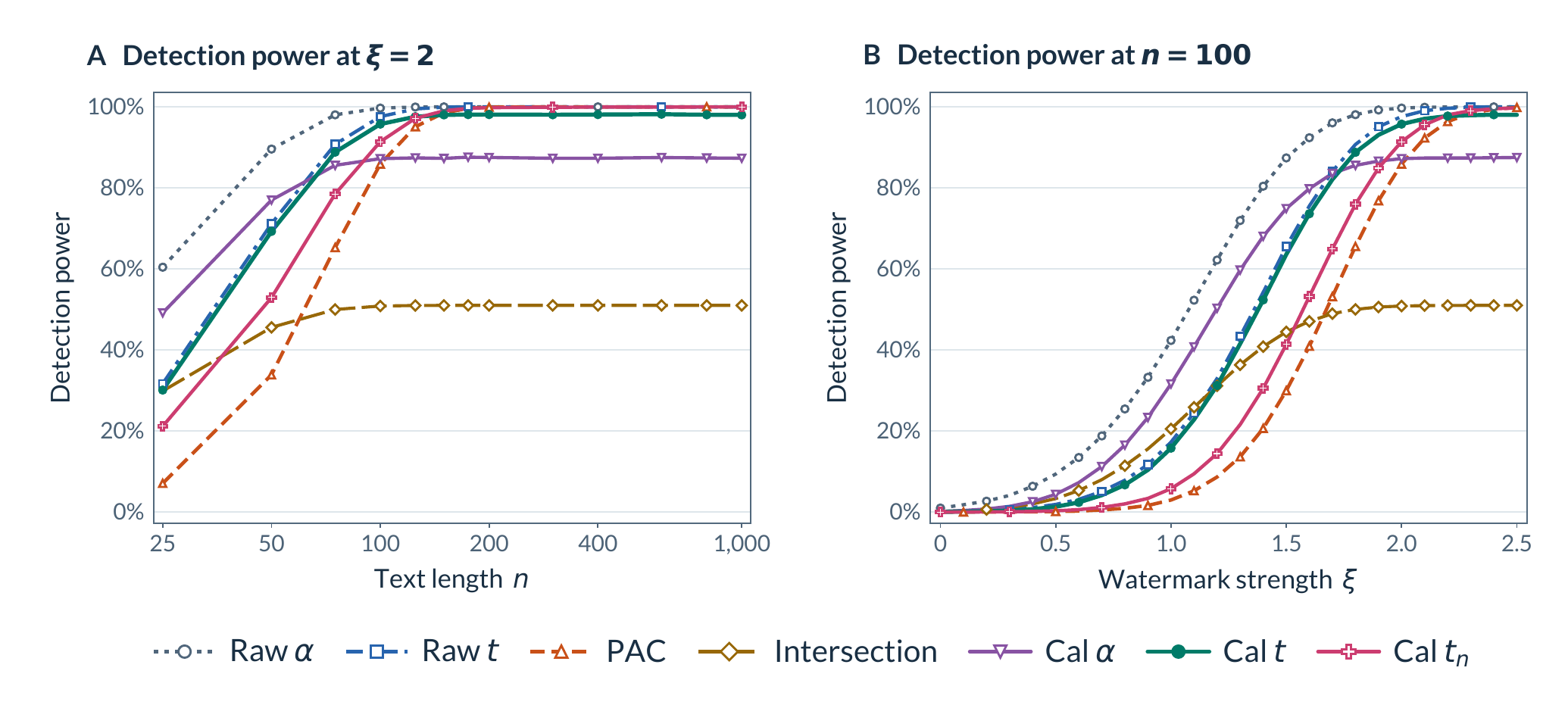}
    \caption{Estimated detection power as a function of text length $n$ at $\xi=2$ (left) and watermark strength $\xi$ at $n=100$ (right).}
    \label{fig:detection_power}
\end{figure}

\subsection{Detection power}
We next investigate the effects of text length and watermark strength on the detection power of the seven detectors. In Figure~\ref{fig:detection_power} (A), we fix $\xi=2$ and vary $n$ over the same grid as in Figure~\ref{fig:fixed_key_fpr} (B). In Figure~\ref{fig:detection_power} (B), we fix $n=100$ and vary $\xi$ from $0$ to $2.5$ in increments of $0.1$. For each pair $(n,\xi)$, we estimate the detection power under the alternative hypothesis based on $B$ independent Monte Carlo replications.

Figure~\ref{fig:detection_power} shows that the power of Raw $\alpha$ and Raw $t$ rapidly approaches one as the text length or watermark strength increases. However, as shown in
Figure~\ref{fig:fixed_key_fpr}, both detectors exhibit substantially inflated FPRs for certain keys. However, the proposed detectors achieve high detection power while maintaining fixed-key FPR control. Among the three calibrated detectors, Cal $\alpha$ performs best for short texts or weak watermarks, while Cal $t_n$ achieves nearly $100\%$ power for long texts or strong watermarks. Cal $t$ exhibits a clear advantage at intermediate text lengths and watermark strengths. In particular, at $n=100$ and $\xi=2$, Cal $t$ achieves a power
of $95.74\%$, exceeding PAC and Intersection by $9.87$ and $44.90$ percentage points, respectively, while retaining $98.1\%$ of the power of Raw $t$. Additionally, we observe that PAC requires longer texts or stronger watermarks to attain comparable power. The power of Intersection levels off at $(m+1)\alpha=51\%$, which is determined by the randomized conformal test. 

\subsection{Effect of calibration sample size}

We also examine the effect of the calibration sample size $m$ on detection power. We fix $n=100$ and $\xi=2$, and vary
$m$ over $m\in\{ 50,60,70,80,90,100,200,300,500,1000,5000\}$. In each replication, we use the same key and watermarked test text across all values of $m$, and take the first $m$ texts from a common sequence of independent calibration texts drawn
from $P$. For each $m$, we recompute the optimal calibration rule $g^*$ for the three proposed detectors. Table~\ref{tab:calibration_size} reports the estimated detection
power of the seven detectors. Since the power of Intersection is bounded above by $\min\{1,(m+1)\alpha\}$, we divide the results into two groups according to whether $(m+1)\alpha<1$ (Panel A) or $(m+1)\alpha\geq 1$ (Panel B).

As shown in Table~\ref{tab:calibration_size}, all three proposed detectors outperform PAC for small $m$, with Cal $t$ achieving the highest power among the four detectors using calibration
data throughout Panel~A. Even with only $50$ calibration texts, Cal $t$ achieves a power of $95.74\%$, close to that of Raw $t$
and substantially higher than those of PAC and Intersection. As $m$ increases, the power of Cal $t$ remains stable at around $96\%$, whereas that of Intersection increases rapidly and approaches that of Raw $\alpha$ for $m\geq 100$. These results highlight the advantage of our calibration method in preserving high detection power while controlling both the fixed-text and fixed-key FPRs, even with limited calibration data.

\begin{table}[t]
\centering
\makeatletter
\long\def\@makecaption#1#2{%
  \centering\normalfont\fontsize{10}{12}\selectfont
  #1: #2\par\vspace{11pt}}
\makeatother
\resizebox{\linewidth}{!}{%
\begin{minipage}{388pt}
\centering
\renewcommand{\baselinestretch}{1}
\normalfont\fontsize{10}{12}\selectfont
\setlength{\parskip}{0pt}
\caption{Detection power (\%) by calibration sample size $m$ at $n=100$ and $\xi=2$. Bold entries indicate the highest power among the four methods that use calibration data.}
\label{tab:calibration_size}
\setlength{\tabcolsep}{3pt}
\renewcommand{\arraystretch}{1.12}
\begin{tabular*}{\linewidth}{@{\extracolsep{\fill}}r*{7}{c}@{}}
\toprule
& \multicolumn{3}{c}{Without calibration data}
& \multicolumn{4}{c}{With calibration data} \\
\cmidrule(lr){2-4}\cmidrule(l){5-8}
$m$ & Raw $\alpha$ & Raw $t$ & PAC & Intersection & Cal $\alpha$ & Cal $t$ & Cal $t_n$ \\
\midrule
\multicolumn{8}{@{}c}{\emph{Panel A. Small calibration samples}} \\
\addlinespace[0.18em]
$50$ & 99.70 & 97.59 & 85.87 & 50.85 & 87.21 & \textbf{95.74} & 91.41 \\
$60$ & 99.70 & 97.59 & 85.87 & 60.81 & 87.53 & \textbf{95.86} & 91.42 \\
$70$ & 99.70 & 97.59 & 85.87 & 70.78 & 88.08 & \textbf{96.02} & 91.45 \\
$80$ & 99.70 & 97.59 & 85.87 & 80.75 & 88.77 & \textbf{96.23} & 91.49 \\
$90$ & 99.70 & 97.59 & 85.87 & 90.72 & 89.04 & \textbf{96.32} & 91.51 \\
\midrule
\multicolumn{8}{@{}c}{\emph{Panel B. Large calibration samples}} \\
\addlinespace[0.18em]
$100$ & 99.70 & 97.59 & 85.87 & \textbf{99.69} & 89.05 & 96.33 & 91.52 \\
$200$ & 99.70 & 97.59 & 85.87 & \textbf{99.70} & 89.32 & 96.46 & 91.54 \\
$300$ & 99.70 & 97.59 & 85.87 & \textbf{99.70} & 89.18 & 96.45 & 91.54 \\
$500$ & 99.70 & 97.59 & 85.87 & \textbf{99.70} & 88.87 & 96.42 & 91.54 \\
$1000$ & 99.70 & 97.59 & 85.87 & \textbf{99.70} & 88.49 & 96.35 & 91.54 \\
$5000$ & 99.70 & 97.59 & 85.87 & \textbf{99.70} & 87.45 & 96.07 & 91.52 \\
\bottomrule
\end{tabular*}
\par\smallskip
\begin{minipage}{\linewidth}
\fontsize{9}{11}\selectfont
\end{minipage}
\end{minipage}%
}
\end{table}

\subsection{Sensitivity to distribution shift}
In this section, we explore the sensitivity of the proposed method to the distribution shift. We fix $n=100$, $\xi=2$ and vary $d$ from $0$ to $0.03$. For each $d$, we recompute the calibration rules for Cal $\alpha$, Cal $t$, and Cal $t_n$ using the corresponding shift bound $d$.
For comparison, we also consider Cal $t$ (ignoring shift), which uses the same initial detector and data as Cal $t$ but applies the calibration rule computed at $d=0$ throughout.

For each $\ell=0,\ldots,n$, we choose a key $k_\ell^\star$ with token $0$ in exactly $\ell$ green lists and token $1$ in all $n$ green lists. For fixed $\ell$, the score distribution
under $P$ is identical across keys. By monotonicity of the rejection probability in the test score, $k_\ell^\star$ maximizes the FPR by assigning the contaminating text $(1,\ldots,1)$ the maximum score $n$. Based on $B$ independent draws from $R\otimes P^m$ per key,
Panel~A of Table \ref{tab:distribution_shift} reports the maximum fixed-key FPR $\max_{0\leq\ell\leq n}
\widehat{\mathrm{FPR}}_{k_\ell^\star}(\phi)$. Panel~B of Table \ref{tab:distribution_shift} reports the estimated detection power
$\widehat{\beta}(\phi;H,P)$ for each $d$, obtained by averaging the rejection probabilities over the same $B$ independent draws from $H\otimes P^m$ across all values of $d$.

The results show that the estimated maximum fixed-key FPRs of all three proposed detectors remain close to $\alpha$ across all values of $d$. In contrast, those of
Intersection and Cal $t$ (ignoring shift) increase steadily with $d$, highlighting the importance of accounting for distribution
shift in calibration. Although the detection power of the proposed detectors decreases as $d$ increases, Cal $t$ retains high power
under mild distribution shifts and outperforms Intersection in both FPR control and detection power for $d\leq 0.015$.

\begin{table}[t]
\centering
\makeatletter
\long\def\@makecaption#1#2{%
  \centering\normalfont\fontsize{10}{12}\selectfont
  #1: #2\par\vspace{11pt}}
\makeatother
\resizebox{\linewidth}{!}{%
\begin{minipage}{404pt}
\centering
\renewcommand{\baselinestretch}{1}
\normalfont\fontsize{10}{12}\selectfont
\setlength{\parskip}{0pt}
\caption{Maximum fixed-key FPR and detection power under distribution shift. Cal $t$ (ignoring shift) uses the calibration rule for $d=0$ at every contamination proportion.}
\label{tab:distribution_shift}
\setlength{\tabcolsep}{2.7pt}
\renewcommand{\arraystretch}{1.12}
\begin{tabular*}{\linewidth}{@{\extracolsep{\fill}}c*{8}{c}@{}}
\toprule
& \multicolumn{3}{c}{Without calibration data}
& \multicolumn{5}{c}{With calibration data} \\
\cmidrule(lr){2-4}\cmidrule(l){5-9}
$d$ (\%) & Raw $\alpha$ & Raw $t$ & PAC & Intersection & Cal $\alpha$ &
Cal $t$ & Cal $t_n$ &
\begin{tabular}[c]{@{}c@{}}Cal $t$\\[-2pt]
{\fontsize{8}{9.5}\selectfont (ignoring shift)}\end{tabular} \\
\midrule
\multicolumn{9}{@{}c}{\emph{Panel A. Maximum fixed-key FPR (\%)}} \\
\addlinespace[0.18em]
0.0 & 100 & 100 & 100 & 1.058 & 1.015 & 1.011 & 1.012 & 1.011 \\
0.5 & 100 & 100 & 100 & 1.297 & 0.999 & 1.021 & 1.008 & 1.207 \\
1.0 & 100 & 100 & 100 & 1.541 & 0.996 & 0.995 & 0.972 & 1.480 \\
1.5 & 100 & 100 & 100 & 1.792 & 1.001 & 0.994 & 1.008 & 1.775 \\
2.0 & 100 & 100 & 100 & 2.040 & 0.991 & 0.987 & 0.983 & 2.116 \\
2.5 & 100 & 100 & 100 & 2.280 & 0.982 & 0.981 & 0.977 & 2.465 \\
3.0 & 100 & 100 & 100 & 2.534 & 0.982 & 0.981 & 0.982 & 2.945 \\
\midrule
\multicolumn{9}{@{}c}{\emph{Panel B. Detection power (\%)}} \\
\addlinespace[0.18em]
0.0 & 99.70 & 97.59 & 85.87 & 50.85 & 87.21 & 95.74 & 91.41 & 95.74 \\
0.5 & 99.70 & 97.59 & 85.87 & 50.85 & 85.48 & 95.36 & 91.35 & 95.74 \\
1.0 & 99.70 & 97.59 & 85.87 & 50.85 & 69.88 & 78.70 & 76.05 & 95.74 \\
1.5 & 99.70 & 97.59 & 85.87 & 50.85 & 51.26 & 61.18 & 59.74 & 95.74 \\
2.0 & 99.70 & 97.59 & 85.87 & 50.85 & 40.14 & 46.81 & 46.53 & 95.74 \\
2.5 & 99.70 & 97.59 & 85.87 & 50.85 & 32.83 & 37.58 & 37.44 & 95.74 \\
3.0 & 99.70 & 97.59 & 85.87 & 50.85 & 27.69 & 31.33 & 31.37 & 95.74 \\
\bottomrule
\end{tabular*}
\par\smallskip
\begin{minipage}{\linewidth}
\fontsize{9}{11}\selectfont
\end{minipage}
\end{minipage}%
}
\end{table}

\subsection{Detection boundary}
\begin{figure}[htbp]
    \centering
    \includegraphics[width=\textwidth]{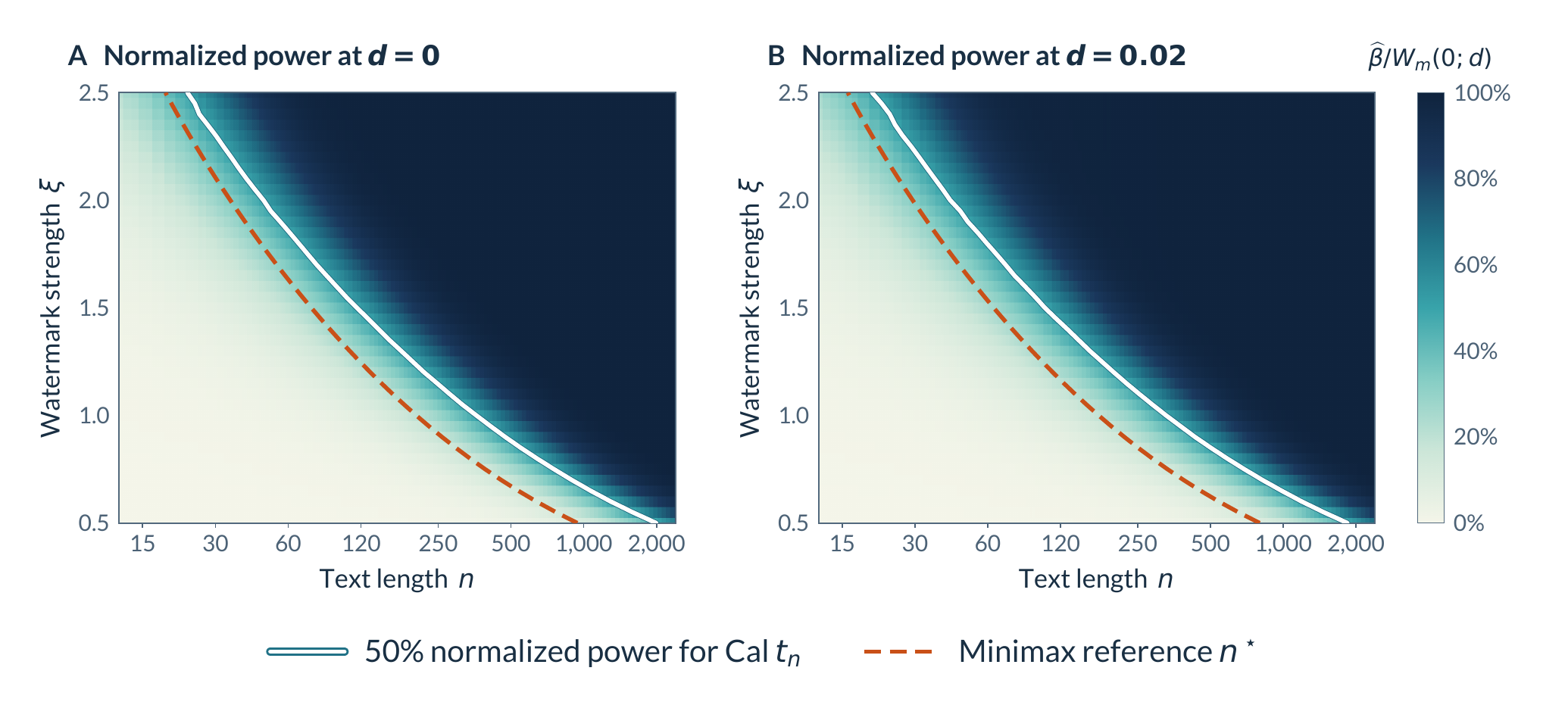}
    \caption{Normalized detection power of Cal $t_n$ for $d=0$   (left) and $d=0.02$ (right), with the empirical (white solid)
    and theoretical (orange dashed) detection boundaries.}
    \label{fig:detection_boundary}
\end{figure}

We finally compare the empirical and theoretical detection boundaries of Cal $t_n$ with $t_n$ given by \eqref{eq:green_list_level}. We consider 176 text lengths from $12$ to $2400$ and vary
$\xi$ from $0.5$ to $2.5$ in steps of $0.05$.
Panels~A and~B of Figure~\ref{fig:detection_boundary} correspond
to $d=0$ and $d=0.02$, respectively.
The colors represent the normalized detection power $\widehat{\beta}(\phi;H,P)/W_m(0;d)$. The orange dashed line shows the theoretical detection boundary
from Corollary~1,
\[
n^\star=\frac{\log\{W_m(0;d)/\alpha\}}{I},
\qquad
I=D_{\mathrm{KL}}\bigl(\mathrm{Ber}(q_\ast)
\,\|\,\mathrm{Ber}(\pi)\bigr),
\]
where $q_\ast$ is given by \eqref{eq:least_favorable_green_prob}. The white solid line shows the empirical detection boundary.
For each $\xi$, we estimate the text length required to achieve $50\%$ normalized detection power by linear interpolation
between two adjacent points on the $\log n$ scale.

Figure~\ref{fig:detection_boundary} shows that the empirical and theoretical detection boundaries exhibit similar trends in both
panels. As the watermark strength increases, shorter texts are required to achieve $50\%$ normalized power. The empirical boundary lies to the right of the theoretical
boundary, particularly for weak watermarks. This gap is partly due to the more stringent initial level $t_n=\alpha/\{nW_m(0;d)\}$
used by Cal $t_n$, which requires longer texts to achieve the same power in finite samples.

\section{Real Data Analysis} 

In real world, a large language model provider often uses the same secret key across many texts.
Even when the FPR averaged over keys is well controlled, the FPR for the deployed key can
substantially exceed the nominal level. We apply our calibration method to the green-list watermark detector (GWD) and evaluate
its ability to control the fixed-key FPR while retaining high detection power with a small calibration sample.

\begin{figure}[t]
    \centering
    \includegraphics[width=\linewidth]{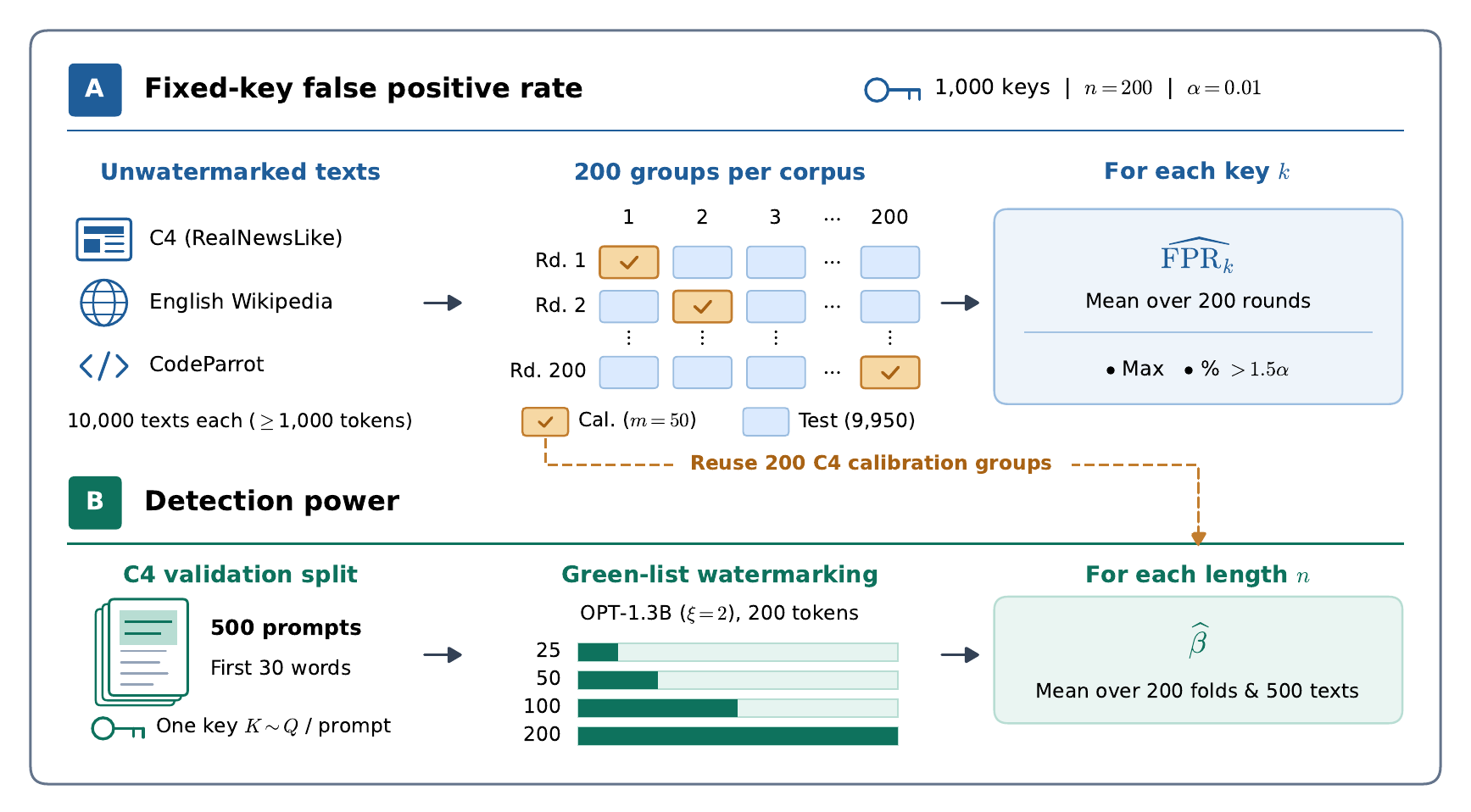}
    \caption{Overview of the real-data experiments evaluating: (A) fixed-key false positive rates and (B) detection power
    of  watermark detectors.}
    \label{fig:real_data_design}
\end{figure}

For the datasets, we select $10000$ documents with at least $1000$ OPT tokens from each of three corpora considered by \citet{dao}. Specifically, we sample news articles from the RealNewsLike subset of C4 \citep{raffel2020exploring}, encyclopedia articles from the November 2023 snapshot of English Wikipedia, and Python source files from the cleaned CodeParrot validation split.
Within each corpus, we randomly partition the $10000$ documents into $200$ disjoint groups of size $m=50$. In each round, we use one group for calibration and the remaining $9950$ documents for testing. Figure~\ref{fig:real_data_design} provides an overview of the data sources and experimental design.

We apply the GWD to the first $n=200$ tokens of each document. We use the OPT tokenizer with vocabulary size $D=50265$ and set the green-list size to $b=12566$. For each text $\boldsymbol{x}$, we take $h_i=x_{i-1}$ for
$i=2,\ldots,n$ and score only the first occurrence of each distinct context. We set $\alpha=0.01$, $t=\alpha/10$, $t_n=\alpha/n$, and $d=0$. In addition to the seven detectors
considered in the simulation studies, we include the randomized conformal test underlying Intersection as a separate benchmark.
Following \citet{dao}, we independently draw $1000$ keys from $Q$ and estimate the FPR for each key by averaging the empirical rejection rates over the $200$ rounds. Table~\ref{tab:real10k_fpr} reports the maximum estimated fixed-key FPR in Panel~A and the percentage of keys with estimated FPR exceeding $1.5\alpha$ in Panel~B.

\begin{table}[t]
\centering
\makeatletter
\long\def\@makecaption#1#2{
  \centering\normalfont\fontsize{10}{12}\selectfont
  #1: #2\par\vspace{11pt}}
\makeatother
\resizebox{\linewidth}{!}{
\begin{minipage}{404pt}
\centering
\renewcommand{\baselinestretch}{1}
\normalfont\fontsize{10}{12}\selectfont
\setlength{\parskip}{0pt}
\caption{Fixed-key false positive rates at $n=200$, $m=50$, and $\alpha=0.01$.}
\label{tab:real10k_fpr}
\setlength{\tabcolsep}{2.7pt}
\renewcommand{\arraystretch}{1.12}
\begin{tabular*}{\linewidth}{@{\extracolsep{\fill}}l*{8}{c}@{}}
\toprule
& \multicolumn{3}{c}{Without calibration data}
& \multicolumn{5}{c}{With calibration data} \\
\cmidrule(lr){2-4}\cmidrule(l){5-9}
Corpus & Raw $\alpha$ & Raw $t$ & PAC & Conformal & Intersection &
Cal $\alpha$ & Cal $t$ & Cal $t_n$ \\
\midrule
\multicolumn{9}{@{}c}{\emph{Panel A. Maximum estimated fixed-key FPR (\%)}} \\
\addlinespace[0.18em]
C4 & 2.320 & 0.400 & 0.040 & 1.148 & 0.708 & 1.016 & 0.350 & 0.040 \\
Wikipedia & 2.440 & 0.400 & 0.040 & 1.143 & 0.747 & 1.071 & 0.351 & 0.049 \\
CodeParrot & 6.870 & 2.380 & 0.160 & 1.159 & 1.011 & 1.082 & 0.957 & 0.238 \\
\midrule
\multicolumn{9}{@{}c}{\emph{Panel B. Percentage of keys with estimated FPR above $1.5\alpha$}} \\
\addlinespace[0.18em]
C4 & 5.50 & 0.00 & 0.00 & 0.00 & 0.00 & 0.00 & 0.00 & 0.00 \\
Wikipedia & 10.30 & 0.00 & 0.00 & 0.00 & 0.00 & 0.00 & 0.00 & 0.00 \\
CodeParrot & 16.20 & 0.30 & 0.00 & 0.00 & 0.00 & 0.00 & 0.00 & 0.00 \\
\bottomrule
\end{tabular*}
\par\smallskip
\begin{minipage}{\linewidth}
\fontsize{9}{11}\selectfont
\end{minipage}
\end{minipage}
}
\end{table}

Table~\ref{tab:real10k_fpr} shows that, with only $m=50$ calibration texts, the maximum estimated fixed-key FPR remains close to the nominal level for Cal $\alpha$ and below it for
both Cal $t$ and Cal $t_n$ across all three corpora. The improvement is most pronounced on CodeParrot, where calibration reduces the maximum estimated FPR from $6.87\%$ to $1.08\%$ for Raw $\alpha$ and from $2.38\%$ to $0.96\%$
for Raw $t$. Moreover, while the proportion of keys with estimated FPRs exceeding $1.5\alpha$ ranges from $5.5\%$ to $16.2\%$ for Raw $\alpha$, no such keys are observed for any of our three calibrated detectors.

We next evaluate the detection power of the eight detectors on watermarked texts generated by OPT-1.3B \citep{zhang2022opt}. We randomly select $500$ articles from the validation split of
C4 RealNewsLike and use the first $30$ words of each article as a prompt. For each prompt, we independently draw a key $K\sim Q$ and generate a watermarked continuation of $200$ tokens. Let $\mu_i$ denote the next-token distribution of
OPT-1.3B given the prompt and the preceding tokens $X_{<i}$. We take $h_1$ to be the last token of the prompt and $h_i=X_{i-1}$ for $i\geq 2$. For each $i\in\mathcal I(X)$,
we generate $X_i$ according to \eqref{eq:green_list_alternative} with $\xi=2$.
For $i\notin\mathcal I(X)$, we sample $X_i$ directly from $\mu_i$. For $n\in\{25,50,100,200\}$, we apply each detector to the
first $n$ tokens of each continuation using the corresponding generation key. We estimate detection power by averaging the rejection probabilities over the same $200$ C4 calibration
groups and then over the $500$ watermarked continuations. 

Table~\ref{tab:real10k_power} highlights the power advantage of our methods with only $m=50$ calibration texts. While the power of Conformal and Intersection levels off at $(m+1)\alpha=51\%$, Cal $\alpha$ already exceeds this bound at $n=25$. Cal $t$ achieves substantially higher power than
PAC for short texts, reaching $80.65\%$ at $n=50$ compared with $56.40\%$ for PAC. At $n=200$, the power of Cal $t_n$ reaches $99.62\%$, nearly matching that of the raw detectors
while maintaining fixed-key FPR control.

\begin{table}[t]
\centering
\makeatletter
\long\def\@makecaption#1#2{%
  \centering\normalfont\fontsize{10}{12}\selectfont
  #1: #2\par\vspace{11pt}}
\makeatother
\resizebox{\linewidth}{!}{%
\begin{minipage}{404pt}
\centering
\renewcommand{\baselinestretch}{1}
\normalfont\fontsize{10}{12}\selectfont
\setlength{\parskip}{0pt}
\caption{Detection power (\%) on OPT-1.3B continuations at $\xi=2$ and $m=50$. Bold entries indicate the highest power among methods that use calibration data.}
\label{tab:real10k_power}
\setlength{\tabcolsep}{2.7pt}
\renewcommand{\arraystretch}{1.12}
\begin{tabular*}{\linewidth}{@{\extracolsep{\fill}}r*{8}{c}@{}}
\toprule
& \multicolumn{3}{c}{Without calibration data}
& \multicolumn{5}{c}{With calibration data} \\
\cmidrule(lr){2-4}\cmidrule(l){5-9}
$n$ & Raw $\alpha$ & Raw $t$ & PAC & Conformal & Intersection &
Cal $\alpha$ & Cal $t$ & Cal $t_n$ \\
\midrule
25 & 74.20 & 47.00 & 16.60 & 37.78 & 35.34 & \textbf{52.39} & 45.39 & 36.52 \\
50 & 94.00 & 83.40 & 56.40 & 47.55 & 46.91 & 66.56 & \textbf{80.65} & 70.72 \\
100 & 99.40 & 98.00 & 89.40 & 50.60 & 50.55 & 70.42 & \textbf{94.73} & 94.28 \\
200 & 99.80 & 99.80 & 99.20 & 50.90 & 50.90 & 70.68 & 96.47 & \textbf{99.62} \\
\bottomrule
\end{tabular*}
\par\smallskip
\begin{minipage}{\linewidth}
\fontsize{9}{11}\selectfont
\end{minipage}
\end{minipage}%
}
\end{table}

\section*{Statement on AI use}

The authors used ChatGPT to assist with language polishing and checking errors preparation of this work. The authors take full responsibility for the content of publication.

\bibliography{bibliography.bib}

\end{document}